\documentclass[lettersize,journal]{IEEEtran}

\usepackage[utf8]{inputenc}
\usepackage{tikz}
\usetikzlibrary{positioning, arrows.meta, fit, backgrounds, calc}
\usepackage{amsmath}
\usepackage{amsfonts}
\usepackage{enumitem}
\usepackage{graphicx}
\usepackage{grffile} %
\usepackage{verbatim}
\usepackage{multirow}
\usepackage{bbding}
\usepackage{adjustbox}
\usepackage{subcaption}
\usepackage{xcolor} %
\usepackage{makecell}
\usepackage{xspace}
\usepackage{hyperref}
\usepackage{tabularx}
\usepackage{subcaption}

\newcommand{\sysname}{VI-SLAM\xspace}

\newcommand{\hvt}[1]{\textcolor{black}{#1}}
\newcommand{\shuyao}[1]{\textcolor{black}{#1}}
\newif\ifrevmark \revmarktrue
\newcommand{\revcolor}{black}
\newcommand{\rev}[1]{\ifrevmark\textcolor{\revcolor}{#1}\else#1\fi}
\newcommand{\revminor}[1]{#1}
\newenvironment{revblock}{\ifrevmark\color{\revcolor}\fi}{}
\newif\ifproofmark \proofmarktrue
\newcommand{\proofrevcolor}{\revcolor}
\newcommand{\proofrev}[1]{\ifproofmark\textcolor{\proofrevcolor}{#1}\else#1\fi}
\newcommand{\rom}[1]{\MakeLowercase{\romannumeral #1}}

\newcommand\subsubcompact[1]{\subsubsection{#1}}

\newcommand{\videodemo}{\url{https://youtu.be/DMVpokZMNzQ}}

\AtBeginDocument{%
  \providecommand\BibTeX{{%
    \normalfont B\kern-0.5em{\scshape i\kern-0.25em b}\kern-0.8em\TeX}}}

\setlist[description]{style=unboxed,leftmargin=0cm}
\begin{document}

\date{}

\title{\rev{Enhancing 3D Visual SLAM via Roadside Infrastructure and Cloud-aggregated References}}
\author{Jiahe~Cui, Shuyao~Shi, Yuze~He, Zhenchao~Ouyang, Jianwei~Niu, and Guoliang~Xing%
\thanks{\rev{An earlier version of this work was published at USENIX NSDI 2024~\cite{cui2024vilam}.} \textit{(Jiahe Cui and Shuyao Shi are co-first authors.) (Corresponding authors: Shuyao Shi and Guoliang Xing.)}}%
\thanks{Jiahe Cui, Shuyao Shi, Yuze He, and Guoliang Xing are with The Chinese University of Hong Kong, Hong Kong, China (e-mail: shuyao97@link.cuhk.edu.hk; glxing@ie.cuhk.edu.hk).}%
\thanks{Zhenchao Ouyang is with the International Innovation Institute of Beihang University, Hangzhou 311115, China.}%
\thanks{Jianwei Niu is with Beihang University, Beijing 100191, China.}}

\maketitle

\begin{abstract}

\textcolor{black}{Visual SLAM is a promising approach for localization and mapping in autonomous driving using cost-effective visual sensors. However, existing visual SLAM frameworks suffer from substantial cumulative drift in real-world driving scenarios. In this paper, we propose VI-SLAM, a system that leverages distributed intelligent roadside infrastructure to achieve high-precision localization and globally consistent mapping for autonomous vehicles. VI-SLAM utilizes scene measurements from infrastructure nodes as global references to correct errors in the locally constructed vehicle map. To handle the non-uniform deformation caused by cumulative drift, VI-SLAM employs a novel elastic point cloud registration method that independently optimizes different parts of the local map for precise alignment with the infrastructure measurement. A lightweight factor graph optimization further corrects the vehicle trajectory and reconstructs the consistent global map. To address gaps in infrastructure coverage, VI-SLAM incorporates a cloud layer that aggregates corrected maps from prior vehicle trips and delivers compact backup references when infrastructure is unavailable or alignment is low-confidence. We implement VI-SLAM on real-world infrastructure testbeds and three vehicle platforms, and collect a dataset covering $17.6\,km$ of driving trajectories with 44 infrastructure nodes across five road scenarios. Extensive evaluations show that VI-SLAM achieves decimeter-level localization and mapping accuracy with consumer-grade cameras across diverse scenarios, and the cloud layer maintains comparable accuracy where infrastructure is unavailable. A video demo is available at \url{https://youtu.be/DMVpokZMNzQ}.} 
\end{abstract}


\section{Introduction}
\label{sec:introduction}

\IEEEPARstart{I}{n} recent years, there has been a significant surge in efforts to develop visual simultaneous localization and mapping (SLAM) systems. Leveraging video streams from cameras, these systems reconstruct the 3D feature point map of their surroundings while simultaneously determining the position and orientation of the cameras~\cite{qin2018vins, elvira2019orbslam, geneva2020openvins, cao2022gvins}. Given the prospect of achieving real-time localization and mapping for autonomous vehicles\footnote{In this paper, the term `vehicle' refers broadly to transportation devices, such as motor vehicles, wheeled robots, drones, etc.} with inexpensive off-the-shelf 2D cameras, visual SLAM systems are envisioned to boost a broad range of applications, such as autonomous driving~\cite{cheng2022review}, robotic logistics~\cite{edgeslam}, and drone delivery~\cite{swarmmap}.

However, as an online localization and mapping paradigm, visual SLAM systems are vulnerable to cumulative drift caused by sensor noises of commodity cameras and errors from feature point extraction and matching~\cite{kazerouni2022survey}. A recent study~\cite{dmvio} shows that current visual SLAM systems can yield up to $75\,m$ of cumulative drift over $2.6\,km$ on real roads. Our real-world case study also shows that a state-of-the-art visual SLAM algorithm~\cite{campos2021orb} exhibits a drift of over \revminor{$15\,m$} after a $400\,m$ drive on a campus road. Such drift not only leads to significant deviations in vehicle localization but also causes inconsistencies in the constructed 3D map.

To address these challenges, existing studies propose to \revminor{utilize loop-closures}~\cite{campos2021orb, tsintotas2022revisiting} or high-precision GNSS locations~\cite{cao2022gvins, chiang2020performance} as global references for error correction. However, loop-closure methods require the presence of looped paths in vehicle trajectories, which is uncommon in \revminor{most real-world driving.} GNSS-based methods rely on GNSS-RTK equipment that can cost up to $\$4,000$ per suite~\cite{novatel} and require the availability of GPS signals. Such limitations present barriers for scenarios such as self-parking in underground garages or \revminor{robotic logistics} in warehouses. \rev{Another emerging paradigm leverages onboard sensors (e.g., LiDARs, advanced depth cameras, and localization devices~\cite{bao2022high}) to build vectorized high-definition (HD) maps~\cite{li2022hdmapnet,he2023vi}, which necessitates high-end sensors and labor-intensive data collection for model training.} \rev{Therefore, developing a robust and cost-effective visual SLAM paradigm is crucial for realizing the vision of pervasive vehicle autonomy.}

\begin{figure}[t!]
\begin{center}
   \includegraphics[trim=20 20 145 260, clip, width=1\linewidth]{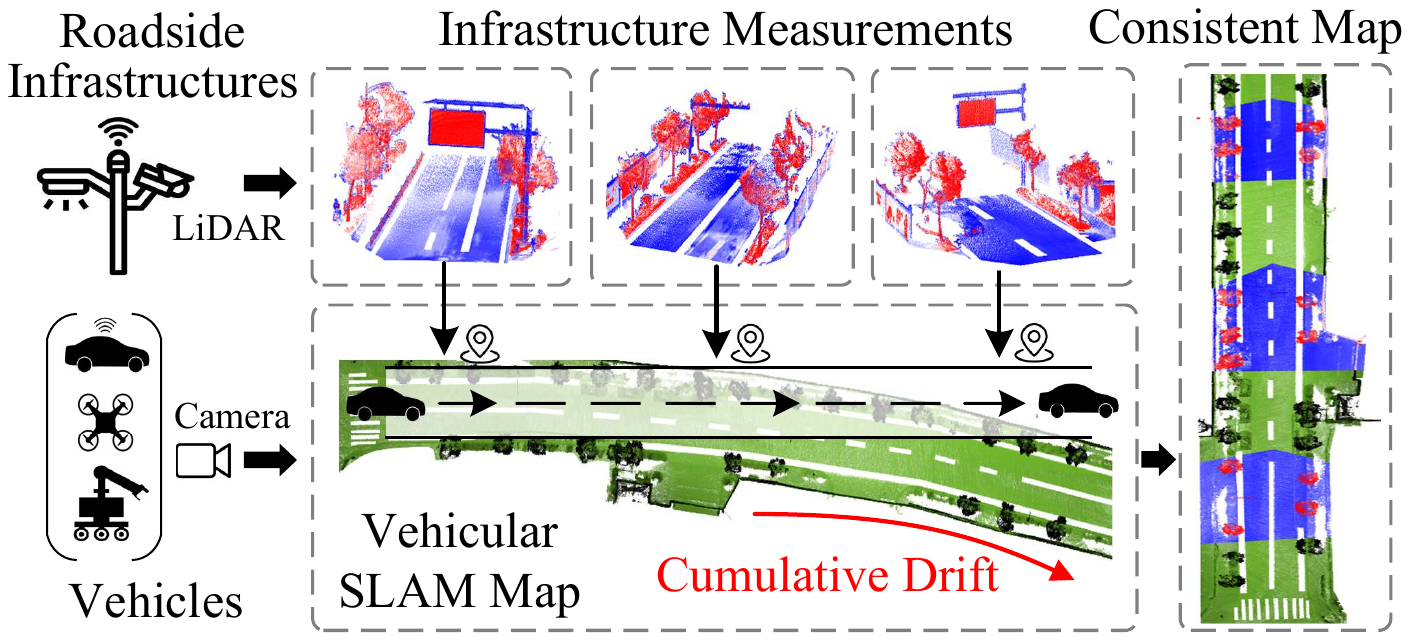}
\end{center}
\vspace{-1em}
\caption{\rev{Infrastructure-assisted visual SLAM.}}
\vspace{-2em}
\label{fig:intro}
\end{figure}

In this work, we exploit intelligent roadside infrastructure, also known as the \revminor{roadside unit (RSU),} to provide a promising solution for enhancing vehicular SLAM. Intelligent roadside infrastructures, equipped with LiDARs and compute units, are increasingly available on public roads~\cite{cress2021intelligent}, campuses~\cite{jiang2023coedge}, parking lots~\cite{perkovic2020smart, fahim2021smart}, and \revminor{factories~\cite{hu2019irobot}, especially} as \revminor{LiDAR prices continue} to decrease~\cite{LiDAR_Market}. Thanks to their stationary nature, infrastructures can obtain accurate localization and measurements of the environmental structure, which serve as reliable references to correct the cumulative drift in SLAM. \revminor{Fig.~\ref{fig:intro} depicted} our \revminor{core idea:} \textit{by opportunistically exploiting the references from infrastructure nodes along the road, vehicles can achieve high-performance visual SLAM over long-distance driving without looped paths or GNSS devices.}

This paper proposes \sysname, the first infrastructure-assisted vehicular SLAM system that harnesses LiDAR measurements from distributed roadside infrastructure in real time. In designing \sysname, we address three key challenges. First, the cumulative drift in visual SLAM \revminor{causes irregular deformation} in the local map constructed by the vehicle, making its alignment with the global references challenging. We address this by devising a novel elastic alignment approach, which optimizes each part of the local map independently to achieve the maximum overlap with the global references. Second, roadside infrastructures may be installed sporadically on roadways so merely aligning the local map with the global references is insufficient for obtaining a consistent global map. \sysname adopts a novel factor graph optimization method to efficiently infer the global map based on the local map and the alignment results. Third, the \revminor{sheer amount} of raw LiDAR point clouds is challenging to share with passing vehicles. Meanwhile, dynamic objects such as vehicles and pedestrians can significantly deteriorate the scene measurements. \sysname proposes a lightweight solution that removes low-occupancy segments of the accumulated point cloud, reducing the \revminor{data volume} while ensuring the accuracy of the static scene measurement. \rev{Lastly, \sysname does not require high-end sensors on vehicles, offering a promising solution for cost-conscious platforms such as \proofrev{ground robots} and drones.}

\textcolor{black}{\proofrev{We further consider the practical constraints of real-world deployment. Infrastructure-based correction may be unavailable along portions of the vehicle trajectory.} A trajectory segment can remain uncorrected when infrastructures are sparsely deployed, or when a received measurement yields low-confidence alignment under a large viewpoint mismatch or marginal FoV overlap. To address these gaps, we further extend \sysname with a cloud layer that aggregates the globally corrected local maps produced as a byproduct of the on-vehicle pipeline. When an infrastructure reference is unavailable or low-confidence, the cloud returns a compact segment in the same planar-feature format as the infrastructure measurement, which the on-vehicle alignment module consumes without modification. Moreover, by comparing uploads over time, the cloud detects environmental changes and triggers the infrastructure to refresh its measurement only when needed.}

\rev{We have implemented \sysname on several real-world testbeds, including smart lampposts and mobile poles as infrastructure, a passenger car, a robot car, and a drone as vehicle platforms.} We collect a new dataset that covers a total of $17.6\,km$ of driving trajectories with 44 infrastructure nodes in five typical real-world road scenarios. Our extensive evaluation shows that \sysname exhibits a localization error within $0.5\,m$ and a mapping error within $0.7\,m$, which \revminor{are} less than \revminor{$15\%$} and \revminor{$40\%$} of the errors of state-of-the-art baselines, respectively, even when the coverage of roadside infrastructure is as low as \revminor{$20\%$}. \textcolor{black}{\proofrev{At this coverage, the cloud layer further improves localization}, reducing the APE from $0.94\,m$ to $0.72\,m$.} Moreover, \sysname only transmits compact scene measurements at around $236\,$KB per frame, which reduces the data volume by about $90\times$ and $17\times$ compared with raw and downsampled point clouds, respectively. Lastly, \sysname achieves an end-to-end system latency within $300\,ms$ for global map correction while updating the local map and vehicle localization at $15\,$Hz. \hvt{A demo video of \sysname on our real-world testbed is available at \videodemo.}

\section{Related Work}

\noindent\rev{\textbf{Visual SLAM.}
Visual SLAM has been attracting growing interest and is considered a key enabling technology for autonomous driving and robotic systems.} \rev{Following the pioneering work, including ORB-SLAM~\cite{mur2015orb} and PTAM~\cite{ptam}, many studies focus on improving the performance of real-time localization and mapping in controlled and small-scale environments such as in buildings and rooms~\cite{geneva2020openvins,dmvio, zhu2022nice, qin2018vins}.} \rev{However, they inevitably suffer from cumulative drift over a long distance.} \rev{Several recent solutions are proposed to mitigate such drift by utilizing loop-closures~\cite{campos2021orb, labbe2019rtab} or GNSS locations~\cite{cao2022gvins, qin2019general, chiang2020performance}.} \rev{However, they require the uncommon looped paths in vehicle trajectories or expansive GNSS equipment, posing a major barrier for adoption in practical autonomous vehicles.} \proofrev{TerraSLAM~\cite{terraslam2025} obtains global coordinates by aligning visual SLAM maps with a pre-acquired cloud-side 3D model through offline semantic alignment, but requires an existing GIS model and a site-survey initialization.}

\noindent\rev{\textbf{Infrastructure-assisted Vehicular Perception.}
Leveraging intelligent roadside infrastructure to assist vehicular perception is an emerging paradigm~\cite{van2018autonomous, liu2020overview}.} \proofrev{A major line of infrastructure-assisted perception research~\cite{orchestrating2025,liu2025edge,kalliola2026self} offloads perception computation to edge servers, with a primary focus on computational efficiency and less emphasis on improving perception or mapping accuracy.} \rev{Several recent studies propose to fuse raw sensor data\proofrev{~\cite{he2021vi,he2022automatch,eventeye_2026}} or perception results~\cite{shi2022vips,2022Handling} from the infrastructure and vehicles.} \rev{These solutions focus on frame-to-frame sensor data registration and are primarily utilized for dynamic object perception.} \revminor{Other studies utilize} wireless communication devices like WiFi~\cite{ibrahim2020wi} or UWB~\cite{hassan2013vehicle} on the infrastructures to assist vehicle localization. \rev{However, they can only achieve low-frequency vehicle localization with meter-level accuracy.} \rev{VI-Map~\cite{he2023vi} leverages the infrastructure to extend the vehicle-side HD map.} \rev{However, it relies on high-end onboard sensors such as LiDARs to build high-quality local maps.} \rev{Moreover, its mapping solution targets autonomous driving on open roadways where regular road structures and markings are typically present.} \rev{As a result, it is ill-suited for cost-conscious vehicles or complex road environments.}

\section{A Motivational Case Study}
\label{sec:limitation}

\begin{figure}[!t]
	\centering
    \begin{subfigure}[b]{1\linewidth}
        \includegraphics[trim=10 365 5 0, clip, width=0.995\textwidth]{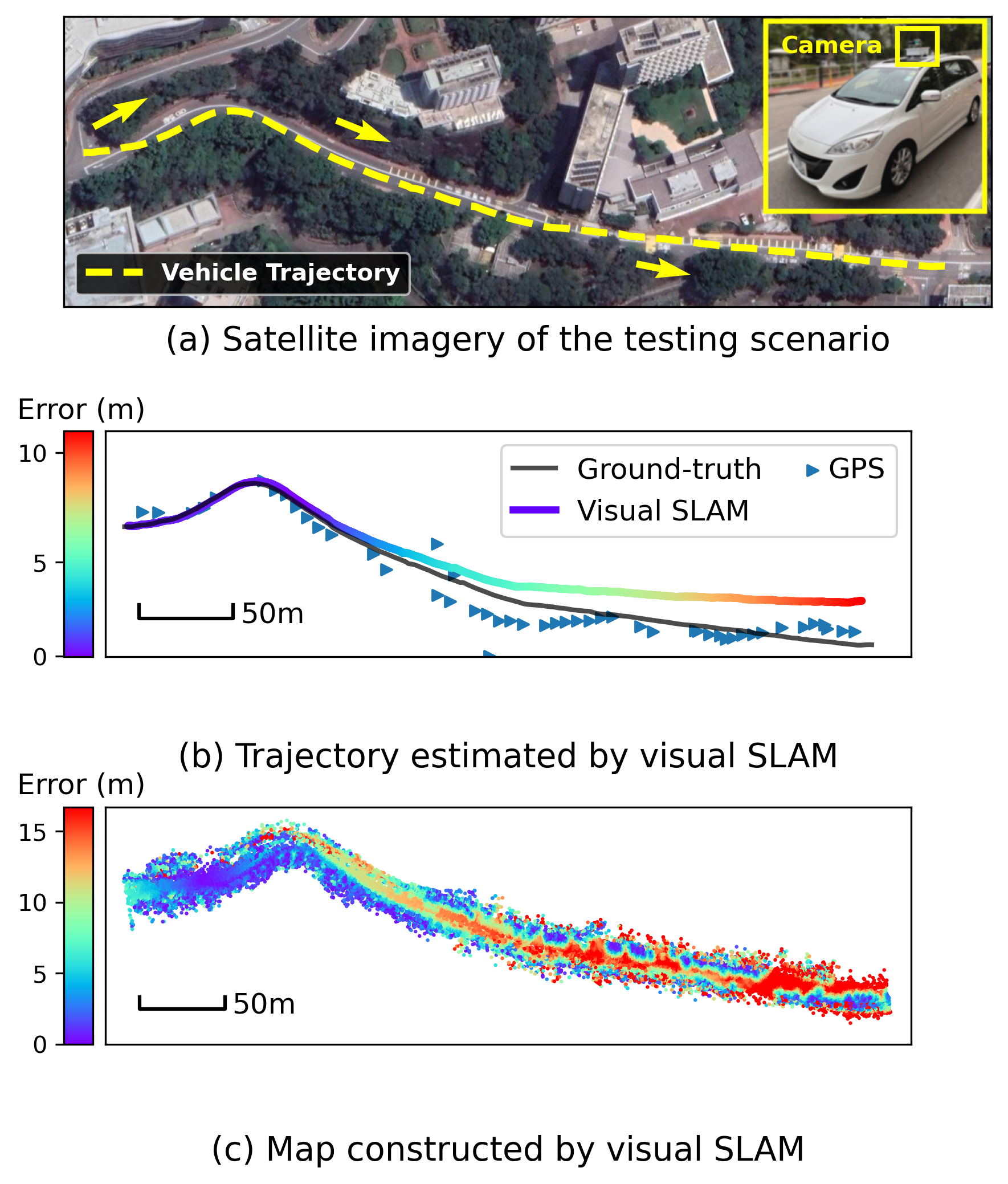}
        \vspace{-1.8em}
        \caption{The real-world test scene and the test vehicle.}
        \label{fig:moti_scene}
    \end{subfigure}

    \begin{subfigure}[b]{1\linewidth}
        \includegraphics[trim=5 215 37 165, clip, width=1\textwidth]{3_Motivation/motivation_map_v2.png}
        \vspace{-2em}
        \caption{Trajectory estimated by visual SLAM.}
        \label{fig:moti_traj}
    \end{subfigure}

    \begin{subfigure}[b]{1\linewidth}
        \includegraphics[trim=5 53 37 326, clip, width=1\textwidth]{3_Motivation/motivation_map_v2.png}
        \vspace{-2em}
        \caption{\rev{3D Map constructed by visual SLAM.}}
        \label{fig:moti_map}
    \end{subfigure}
	\caption{A motivational case study. }
    \vspace{-2em}
	\label{fig:motivation_study} 
\end{figure}

Visual SLAM technologies \revminor{encounter several} unique challenges in driving scenarios. \rev{To illustrate these challenges, we present a real-world motivational case study to understand the performance of current visual SLAM approaches.}

We conducted a test drive using a passenger vehicle along a campus road of around $450\,m$, as depicted in Fig.~\ref{fig:motivation_study}(a). \rev{The test vehicle equips a RealSense 2D camera, a consumer-level GPS receiver, and a high-precision GNSS-RTK unit for groundtruth collection.} \rev{We employ ORB-SLAM3~\cite{campos2021orb}, a state-of-the-art visual SLAM algorithm, to perform vehicular visual SLAM.} \revminor{Fig.~\ref{fig:motivation_study}(b) compares} the estimated vehicle trajectory and the ground truth. Initially (e.g., within the first $100\,m$), the estimated trajectory closely aligns with the ground truth. \revminor{However, a noticeable drift occurs} as the vehicle continues to drive. \rev{When the trajectory exceeds $400\,m$, the drift is as large as $10\,m$.} \rev{This drift is attributed to accumulated errors from the tracking and local mapping modules.} In \revminor{real-world driving scenarios,} dynamic objects and rapid perspective changes \revminor{often cause} incorrect feature associations between consecutive frames. \rev{Lacking external constraints, these errors accumulate over time and lead to increasing drift in both the estimated trajectory and the constructed map.} \rev{As shown in Fig.~\ref{fig:motivation_study}(c), the map points can exhibit a drift up to $15\,m$ at the end of the constructed map.}

\rev{Two widely adopted methods to mitigate the cumulative drift are to leverage loop-closures~\cite{kazerouni2022survey, campos2021orb, labbe2019rtab} or high-end GNSS devices~\cite{kiss2019gps,cao2022gvins}.} \rev{However, the loop-closure methods require the vehicle to revisit previously traversed locations frequently, which is impractical in many scenarios.} \rev{Additionally, rapidly changing road and traffic conditions can significantly decrease the accuracy of looped path detection.} For methods that utilize global positioning, Fig.~\ref{fig:motivation_study}(b) shows that consumer-level GPS cannot consistently provide accurate localization (with an average error over $5\,m$). In scenarios with \revminor{severe occlusions} such as underground parking garages, vehicles can even fail to obtain localization signals for extended periods. Therefore, a significant gap remains between existing visual SLAM technologies and the vision of \revminor{pervasive vehicle autonomy.}

\newcommand{ \Minit }{\ensuremath{\mathcal{M}}\xspace}
\newcommand{ \Mpinit }{\ensuremath{\mathbf{m}_j}\xspace}
\newcommand{ \Tinit }{\ensuremath{\mathcal{T}}\xspace}
\newcommand{ \C }{\ensuremath{\mathcal{C}}\xspace}

\newcommand{ \Pinf }{\ensuremath{\mathcal{P}_k}\xspace}

\newcommand{ \Tinf }{\ensuremath{\mathbf{I}^k}\xspace}

\newcommand{ \M }{\ensuremath{\tilde{\mathcal{M}}}\xspace}

\newcommand{ \Mp }{\ensuremath{\mathbf{m}_j}\xspace}

\newcommand{ \T }{\ensuremath{\tilde{\mathcal{T}}}\xspace}

\newcommand{ \Ti }{\ensuremath{\mathbf{T}_i}\xspace}

\newcommand{ \Tinext }{\ensuremath{\mathbf{T}_{i+1}}\xspace}

\newcommand{ \NormN }{\ensuremath{\mathbf{n}_j}\xspace}
\newcommand{ \NormQ }{\ensuremath{\mathbf{q}_j}\xspace}

\newcommand{ \ResGeo }{\ensuremath{\mathbf{d_{geo}}}\xspace}
\newcommand{ \ResVis }{\ensuremath{\mathbf{r_{vis}}}\xspace}

\newcommand{ \MA }{\ensuremath{\tilde{\mathcal{M}^*}}\xspace}
\newcommand{ \TA }{\ensuremath{\tilde{\mathcal{T}^*}}\xspace}
\newcommand{ \TAi }{\ensuremath{\mathbf{T}_i^*}\xspace}

\newcommand{ \Mglobal }{\ensuremath{\mathcal{M}_{global}}\xspace}
\newcommand{ \Tglobal }{\ensuremath{\mathcal{T}_{global}}\xspace}

\newcommand{ \B }{\ensuremath{\mathbf{B}_{i}^{i+1}}\xspace}
\newcommand{ \J }{\ensuremath{\mathbf{J}}\xspace}
\newcommand{ \Jp }{\ensuremath{\mathbf{J}_\pi}\xspace}

\newcommand{ \VZ }{\ensuremath{\mathbf{0}}\xspace}

\newcommand{ \R }{\ensuremath{\mathbf{R_i}}\xspace}

\section{Design of \sysname}
\label{sec:system_design}

\begin{figure*}[!t]
 \begin{center}
  \includegraphics[trim=15 2 2 18 , clip, width=0.95\textwidth]{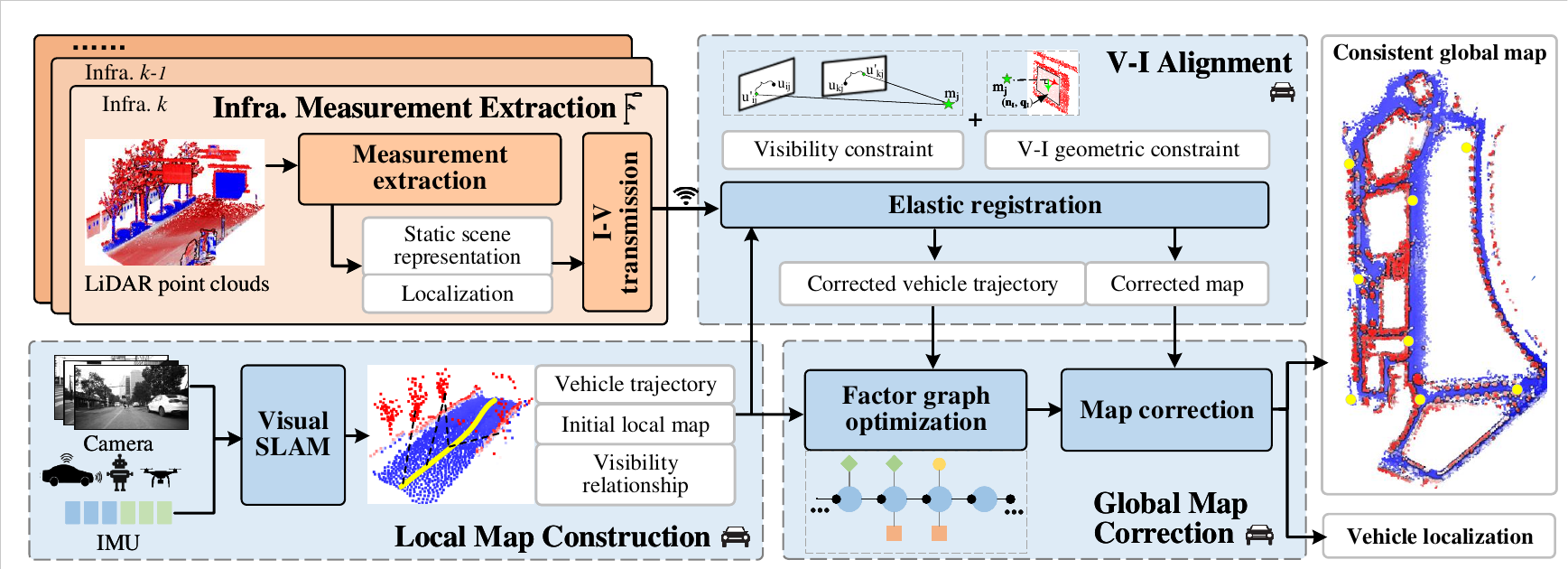}
 \end{center}
   \caption{System architecture of \sysname.  \rev{The orange and blue boxes denote modules on the infrastructure and the vehicle, respectively}.
}
 \label{fig:arch}
 \vspace{-1.5em}
\end{figure*}

\subsection{Overview}
\label{subsec:system_overview}

\rev{As discussed in Sec.~\ref{sec:limitation}, current visual SLAM suffers from significant mapping errors in real-world driving scenarios that existing methods cannot reliably correct.} \rev{We address these challenges by exploiting increasingly available intelligent roadside infrastructure equipped with LiDARs, V2X, and compute units.} \rev{Recent work has demonstrated the feasibility of collaborative 3D perception between autonomous vehicles and such roadside infrastructures with inexpensive low-end LiDARs (US \$1,000 per unit)~\cite{jiang2023coedge, shi2022vips, 2022Handling}.} Thanks to their stationary nature, infrastructures can obtain accurate localization and measurements of the environmental structure, which serve as reliable references to correct the cumulative drift in \revminor{visual SLAM.} \rev{By leveraging such references opportunistically, vehicles can achieve high-performance SLAM over long distances even without looped paths or precise GNSS localization.} We propose \sysname, the first infrastructure-assisted vehicular SLAM system that harnesses LiDAR measurements from distributed roadside infrastructures in real time. Fig.~\ref{fig:arch} shows the overview of \sysname, which consists of a module on infrastructure and three modules on the vehicle.

On the infrastructure side, the \textit{infrastructure measurement extraction} \revminor{(Sec.~\ref{sec:infrastructure_measurement_extraction}) module} extracts a lightweight scene representation from the accumulated LiDAR point clouds. By filtering out dynamic objects and merging redundant points, it obtains a compact measurement of the environmental structure. \rev{This measurement serves as the \textit{global references}, which is broadcast to all surrounding vehicles.}

On the vehicle side, the \textit{local map construction} (Sec.~\ref{subsec:local_map_construction}) module employs existing visual SLAM modules and \revminor{onboard sensors} to \revminor{continuously construct} an initial 3D local map. To be compatible with diverse visual SLAM frameworks, it extracts three \revminor{data types} common to most existing approaches: the feature point map, the historical vehicle trajectory, and the visibility relationship between them. Once the vehicle receives the global references from the infrastructure, the \textit{vehicle-infrastructure alignment} (Sec.~\ref{subsec:vi_alignment}) module aligns the local feature point map with the infrastructure measurement to correct the overlapped part of the local map and the corresponding vehicle trajectory. In particular, we devise a novel elastic alignment approach to address the deformation in local 3D maps that renders conventional rigid-body point cloud registration ineffective. Finally, the \textit{global map correction} (Sec.~\ref{subsec:global_map_fusion}) module leverages the corrected trajectory to amend the historical trajectory and the entire feature point map. It adopts a novel \revminor{factor-graph-based representation} that encodes only the lightweight vehicle trajectory and the alignment results. By \revminor{iteratively correcting} the historical trajectory, it \revminor{efficiently infers} a consistent global map based on the visibility relationship. To reduce compute overhead, the \textit{local map construction} runs continuously, while the \textit{vehicle-infrastructure alignment} and \textit{global map correction} are triggered by \revminor{each incoming global reference} and run in parallel.

\subsection{Local Map Construction}
\label{subsec:local_map_construction}

We employ the tracking and the local mapping modules from visual SLAM frameworks on the vehicle to continuously estimate the vehicle location and construct an initial local map based on the camera's image sequences. However, existing visual SLAM frameworks have diverse designs due to different sensor configurations and feature extraction methods~\cite{campos2021orb, qin2018vins, zhu2022nice}, resulting in a multitude of map representations and data formats. To ensure robust compatibility across these visual SLAM frameworks, \sysname carefully extracts three data types: (\rom{1}) The initial 3D feature point map \revminor{$\Minit = \{\Mpinit \in \mathbb{R}^3\}$, where} \Mpinit is the \revminor{3D coordinate} of the $j$\revminor{th map point.} (\rom{2}) The estimated vehicle trajectory $\Tinit = \{\Ti\}$, \revminor{where $\Ti = (\mathbf{R}_i, \mathbf{t}_i) \in SE(3)$} is the vehicle pose at time $i$, and $\mathbf{R}_i$ and $\mathbf{t}_i$ are its rotation and translation components. (\rom{3}) The visibility relationship \C between \Minit and \Tinit. This visibility relationship indicates that a feature point in \Minit can be observed by the vehicle at different positions along \Tinit, denoted by a set of tuples as
\begin{equation}
\C=\left\{ (i, j, u, v) \big| \Ti \in \Tinit, \Mpinit \in \Minit, \, u, v \in \mathbb{Z} \right\}
\end{equation}
where the tuple $(i, j, u, v)$ indicates that the map point \Mpinit can be observed by vehicle at pose \Ti, and this observation corresponds to a 2D feature point $(u,v)$ on the camera image captured at \Ti. These three types of data are common to most existing visual SLAM pipelines, depicting all the map point information in the initial local map and the spatial-temporal relationships between them.

\subsection{\hspace{-0.2em}Infrastructure Measurement Extraction}
\label{sec:infrastructure_measurement_extraction}

This module runs on each infrastructure node to generate an accurate 3D measurement of the surrounding environment from its LiDAR. \rev{This measurement consists of a set of points processed from the LiDAR point clouds over a period of time.} Thanks to the precise nature of LiDAR and the fixed location of the infrastructure, these points have global coordinates with errors within millimeters. Therefore, measurements from infrastructure distributed along the vehicle trajectory can serve as ideal global references to assist visual SLAM.

\noindent\textbf{Measurement Extraction.}  LiDAR point clouds from \revminor{roadside infrastructure} can be highly dynamic due to moving objects such as vehicles and pedestrians. \rev{These dynamic points have no correspondence in the vehicle's local map and cannot serve as global references.} \revminor{Existing filtering methods}~\cite{guo2020deep} typically use deep neural networks and incur substantial computation overhead. Inspired by~\cite{kim2020remove}, we design a lightweight approach based on the accumulated point cloud. Specifically, we accumulate the LiDAR frames over a time period (e.g., 5 seconds) as a dense point cloud. We then voxelize this point cloud and calculate the occupancy of each voxel (i.e., the number of points in it). Since static objects are \revminor{consistently present} across all the LiDAR frames, their voxels have higher occupancy. We filter out the \revminor{low-occupancy voxels} and merge the remaining points to the center of each voxel, obtaining a compact measurement of the static scene. \rev{Finally, we estimate a planar feature (i.e., the tangent-plane parameters) for each remaining point and denote the final point set from the $k$th infrastructure node as \Pinf.}

\noindent\rev{\textbf{Infrastructure-Vehicle (I-V) Transmission.} Since \Pinf captures only the static scenes around the infrastructure, it stays valid as long as the surrounding structure does not change.} \rev{The infrastructure therefore extracts \Pinf once and broadcasts it to all passing vehicles, instead of re-running extraction per vehicle or per frame.} This \revminor{substantially reduces} the computational and communication overhead on the infrastructure and improves the scalability of our infrastructure-assisted SLAM framework. \rev{The extraction is re-triggered only when environmental changes within the infrastructure's coverage region are detected, as described in Sec.~\ref{subsec:cloud_infra_update}.}

\begin{figure}[!t]
\begin{center}
   \includegraphics[trim={50 90 100 80},clip, width=1\linewidth]{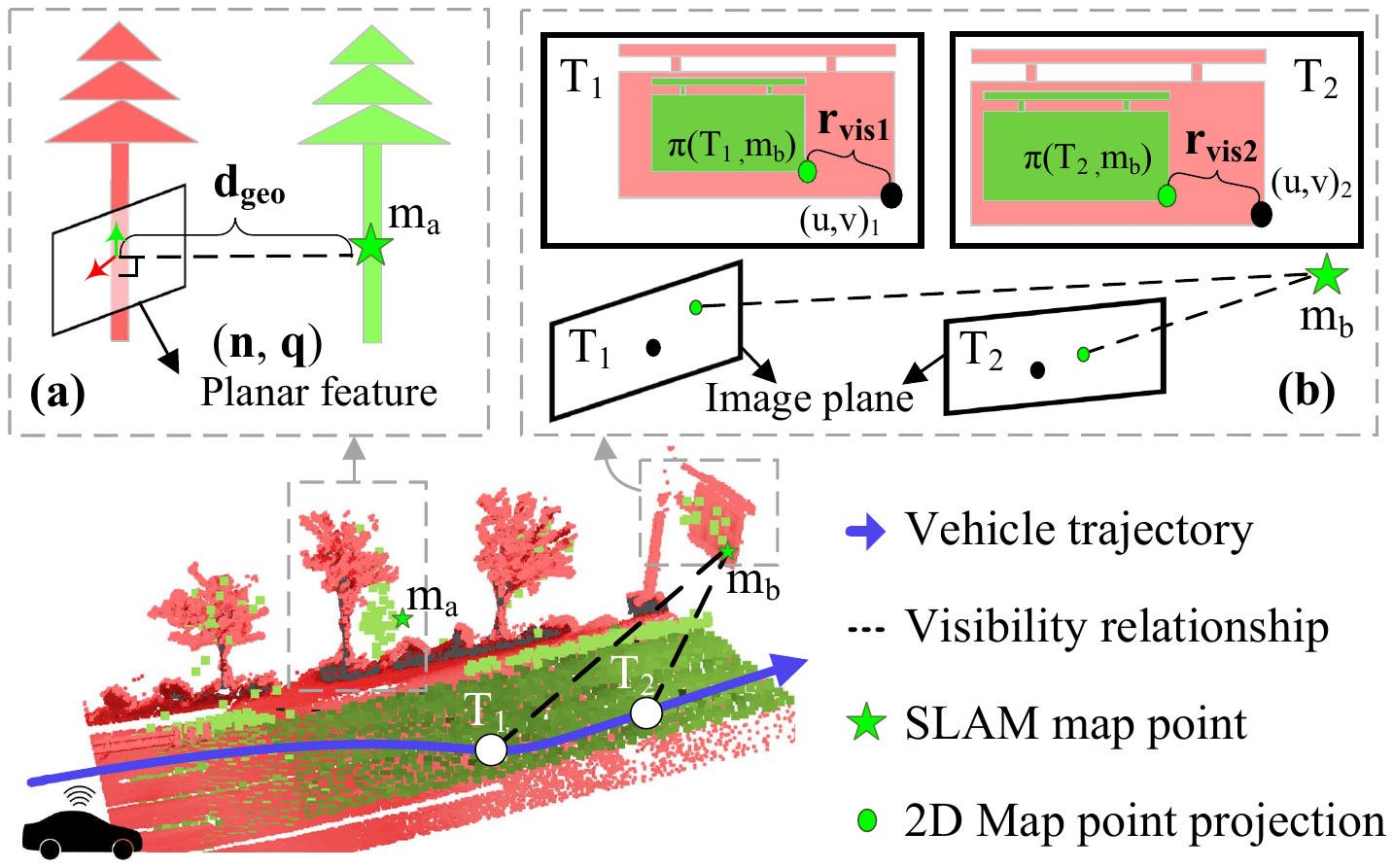}
\end{center}
\caption{Illustration of (a) \textit{geometry constraint} and (b) \textit{visibility constraint} in the vehicle-infrastructure alignment. The red point cloud is the global reference from the infrastructure, and the green one is the constructed local map.}
\label{fig:vi_alignment}
\vspace{-1.5em}
\end{figure}

\begin{figure*}[htb]
\begin{center}
   \includegraphics[trim={25 10 355 690},clip, width=0.85\textwidth]{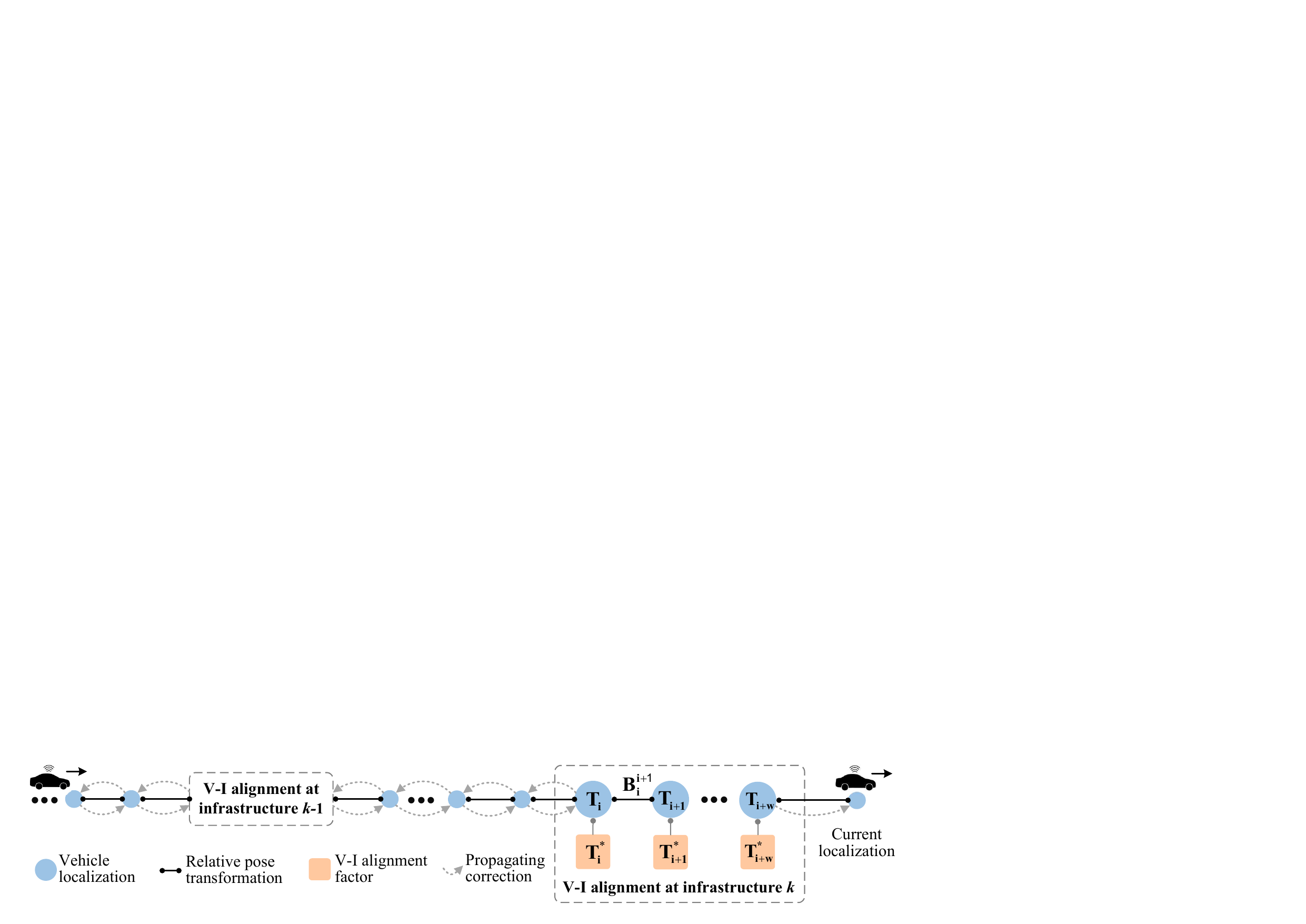}
\end{center}
\caption{ Illustration of the factor graph construction and optimization. The nodes and factors denote the poses along the original vehicle trajectory and the trajectory corrected with global references, respectively. By optimizing this factor graph, \sysname can efficiently correct historical and upcoming vehicle poses.}
\label{fig:factor_graph}
\vspace{-1.5em}
\end{figure*}

\subsection{Vehicle-Infrastructure (V-I) Alignment}
\label{subsec:vi_alignment}

\rev{When a vehicle passes an infrastructure node, the field of view of its sensors usually overlaps with that of the infrastructure, so the LiDAR measurement from the infrastructure (i.e., \Pinf) and the corresponding part of the vehicle's local map (i.e., \Minit) depict the same scene.} By aligning \Minit to the global reference \Pinf, the vehicle can correct the errors in the overlapped part of \Minit and the corresponding part of vehicle trajectory \Tinit. We denote these local map and vehicle trajectory segments as \M and \T, respectively.

\revminor{However, conventional} point cloud registration is ill-suited for this task. It assumes a rigid-body transformation between \M and \Pinf, under which the misalignment of each map point \Mp in \M is uniform. In practice, \Minit is accumulated frame-by-frame during visual SLAM, with errors from feature point extraction and pose estimation \revminor{compounded over time.} \rev{The misalignment between different segments of \M and the corresponding segments in \Pinf is thus not uniform.}

To address this issue, we design an elastic point cloud registration approach. Our key idea is to optimize each part of \M independently to achieve the maximum overlap with \Pinf. This is \revminor{achieved through} two types of constraints: \textit{geometry constraint} and \textit{visibility constraint}. As illustrated in Fig.~\ref{fig:vi_alignment}, the \textit{geometric constraint} restricts the points within \M to their closest planes in \Pinf, while the \textit{visibility constraint} further locates each point in the plane using its coordinates from different viewpoints on the trajectory.

\noindent\textbf{Geometry Constraint.} We first associate each map point \Mp with a plane in \Pinf by searching its nearest plane feature $(\NormN, \NormQ)$ estimated during infrastructure measurement extraction \revminor{(Sec.~\ref{sec:infrastructure_measurement_extraction}), where} \NormN is the plane's normal and \NormQ its center. The distance from \Mp to the plane is calculated by:
\begin{equation}
    \ResGeo ( \Mp ) = \left( \Mp  - \NormQ  \right)^T \cdot \NormN
    \ ,
\end{equation}
which denotes the misalignment between \Mp and its corresponding object in \Pinf. \rev{Minimizing $\ResGeo(\Mp)$ across \M thus constrains all map points closer to \Pinf.}

\noindent\textbf{Visibility Constraint.} The geometry constraint can locate \Mp to a plane but cannot determine its position within the plane. \rev{We thus further constrain \Mp using its visibility from different positions on \T.} \rev{As discussed in Sec.~\ref{subsec:local_map_construction}, this visibility is captured by the relationship \C.} We project \Mp back to the images captured at these locations. If \Mp is accurate, its projection should be consistent with the corresponding 2D feature point. We calculate the distance between them by:
\begin{equation}
    \ResVis ( \Mp, \T ) =
        \sum_i {
            \Big\lVert
            \pi
                \left(
                    ( \Ti )^{-1} \Mp
                \right)
            -
            \left( u, v \right)^T
            \Big\rVert
        }
\,,
\end{equation}
where $\pi(\cdot)$ is the projection function and $(i,j,u,v)\in\C$. Minimizing $\ResVis(\Mp,\T)$ thus ensures \Mp's consistency from different viewpoints on the vehicle trajectory.

By combining both constraints across all map points, we formulate the alignment of \M and \T as the optimization:
\begin{equation}
\label{eq:r_align}
\T^*, \M^*
=
\arg \min_{ \T , \M }{
        \sum_j {
            \Big\lVert
            \begin{bmatrix}
                \ResGeo \\
                \ResVis
            \end{bmatrix}
            \Big\rVert ^2 _2
        }
}
\,,
\end{equation}
where the \revminor{2-norm combines} \ResGeo and \ResVis as \revminor{they approximate} the normal and radial distances between \Mp and the groundtruth. \rev{Solving this requires the Jacobian of $[\ResGeo , \ResVis]^T$ w.r.t. all the poses and map points within \M:}
\begin{revblock}
\begin{equation}
\J =
\left[
\begin{array}{cccccc}
    \multirow{2}{*}{\dots} &
    \VZ &
    \multirow{2}{*}{\dots} &
    \NormN &
    \multirow{2}{*}{\dots} \\
     &
    - \Jp \Big\lfloor (\Ti)^{-1} \Mp \Big\rfloor_\wedge &
     &
    \Jp (\R)^{-1} &
\end{array}
\right]
\,,
\end{equation}
\end{revblock}
\rev{where \Jp is the Jacobian of the projection function $\pi$, \R is the rotation component of \Ti, and $\lfloor \cdot \rfloor_\wedge$ is the skew-symmetric operator~\cite{Sol2017Quaternion}.} \rev{Directly computing \J is costly given the many map points in \M.} \rev{However, only those \Mp and \Ti that meet the visibility constraint yield non-zero elements in \J.} \rev{Such sparsity lets us solve Eqn.~\ref{eq:r_align} efficiently with the sparse Levenberg-Marquardt algorithm~\cite{2021Stability}.}

\shuyao{\noindent\textbf{Registration Score.} The alignment can be unreliable when \M and \Pinf have small FoV overlap or are observed from very different viewpoints. We thus compute a registration score on the optimized $\M^*$ and $\T^*$:
\begin{equation}
\label{eq:reg_score}
s_{\text{reg}} = \rho_{\text{geo}} \cdot \exp\!\big(-\bar{r}_{\text{vis}} / \sigma_{\text{vis}}\big)
\,,
\end{equation}
\rev{where $\rho_{\text{geo}}$ is the fraction of map points in $\M^*$ with $|\ResGeo|$ below the infrastructure noise floor, $\bar{r}_{\text{vis}}$ is the average \ResVis over \C, and $\sigma_{\text{vis}}$ normalizes the pixel residual.} \rev{A small $\rho_{\text{geo}}$ reflects limited FoV overlap, and a large $\bar{r}_{\text{vis}}$ reflects viewpoint mismatch.} \rev{If $s_{\text{reg}}$ falls below a threshold $\tau_{\text{reg}}$, the V-I alignment is treated as low-confidence and the vehicle requests a backup reference from the cloud (Sec.~\ref{subsec:cloud_segment_extraction}).}}

\subsection{Global Map Correction}
\label{subsec:global_map_fusion}

After the alignment, the latest part of the initial local map and the vehicle trajectory are corrected (i.e., \MA and \TA) based on the global references. Ideally, if the infrastructure nodes are densely distributed with their FoV covering the entire road, an accurate global map can be obtained by stitching all the corrected map segments. However, the varied density of roadside infrastructure makes such comprehensive coverage uncommon. \rev{A challenge is thus to utilize \MA and \TA to further correct the historical and upcoming parts of \Minit and \Tinit to obtain a consistent global map.}

\revminor{However, directly correcting \Minit incurs} significant compute overhead, as millions of map points in \Minit have to be adjusted based on \MA. \rev{To address this, we adopt a novel factor-graph-based representation that encodes only the original vehicle trajectory \Tinit (with only hundreds of poses) and its corrected part \TA.} \rev{By optimizing this lightweight graph, we amend the historical and upcoming poses in $\Tinit-\TA$ that are uncovered by infrastructure measurements.} \rev{The corrected global map can then be efficiently inferred from the corrected \Tinit and the visibility relationship \C (see Sec.~\ref{subsec:local_map_construction}) between \Tinit and the feature points in \Minit.}

\revminor{Specifically, Fig.~\ref{fig:factor_graph} shows} the factor graph construction and optimization. The nodes denote the 3D poses along the original trajectory \Tinit, and the binary edge \B between two neighbor nodes represents the relative pose transformation between them. For the trajectory segment \T corrected by the infrastructure's global references, the corrected coordinate \TAi acts as the factor of node \Ti. We optimize the value of nodes without factors under the constraints of all the binary edges and factors:
\begin{equation}
\resizebox{\linewidth}{!}{$\displaystyle
\Tinit^* = \arg\min_{\Tinit} \sum_{\Ti \in \Tinit} \| E(\Tinext, \Ti \B) \|^2 + \sum_{\TAi \in \TA} \| E(\Ti, \TAi) \|^2
$}
\,,
\end{equation}
where $E(\cdot, \cdot)$ calculates the error between two poses. This is \revminor{solved efficiently} by the incremental factor graph optimization method \cite{kaess2012isam2}, which iteratively corrects each node under the constraints of its connected edges. This yields the entire corrected trajectory $\Tinit^*$. Using the visibility relationship \C between the trajectory and the feature points in \Minit, we then infer the map points from $\Tinit^*$ and reconstruct a consistent global map $\Minit^*$.

\color{black}

\section{Cloud-assisted \sysname}
\label{sec:cloud_design}

\sysname's error correction relies on V-I alignment opportunities along the vehicle trajectory, but such opportunities are not always available\proofrev{. A} trajectory segment can be left uncorrected either when no infrastructure measurement is received (e.g., between sparsely deployed infrastructure nodes, or under interrupted V2X transmission), or when a received measurement fails to align or yields low-confidence V-I alignment (i.e., a low registration score $s_{\text{reg}}$ in Sec.~\ref{subsec:vi_alignment}, caused by a large viewpoint mismatch between the vehicle and the infrastructure or marginal field-of-view overlap with the vehicle's local map). In both cases, cumulative drift accrues unchecked on the affected segment. Therefore, we further extend \sysname with a cloud-layer architecture that addresses these cases without modifying any on-vehicle or on-infrastructure component. The cloud aggregates the globally corrected local maps that vehicles produce as a byproduct of the on-vehicle pipeline (Sec.~\ref{sec:system_design}), and uses this record both as a backup global reference to the vehicle, delivered in the same planar-feature format as \Pinf so that the V-I alignment module (Sec.~\ref{subsec:vi_alignment}) consumes it unchanged, and as an adaptive trigger to the infrastructure that refreshes the measurement extraction (Sec.~\ref{sec:infrastructure_measurement_extraction}) only when the environment has evolved. Recent work has explored edge-assisted SLAM computation~\cite{orchestrating2025} and localization against existing GIS maps~\cite{terraslam2025}. Our cloud layer can run on edge nodes or back-end servers within a vehicular edge-to-cloud architecture, and supports map reuse across vehicles, as explored more broadly in participatory mapping~\cite{mapplusplus2024}. Vehicles upload their constructed global maps only after a trip ends, keeping map upload and aggregation outside the real-time \proofrev{processing of on-vehicle \sysname}.

\begin{figure}[t]
    \color{black}
    \centering
    \definecolor{cloudVehicleBg}{HTML}{DEEBF6}
    \definecolor{cloudInfraBg}{HTML}{FBE5D5}
    \definecolor{cloudVehicleModule}{HTML}{BDD7EE}
    \definecolor{cloudInfraModule}{HTML}{F8CBAD}
    \definecolor{cloudBg}{HTML}{C5E0B3}
    \definecolor{cloudModule}{HTML}{A8D08D}
    \input{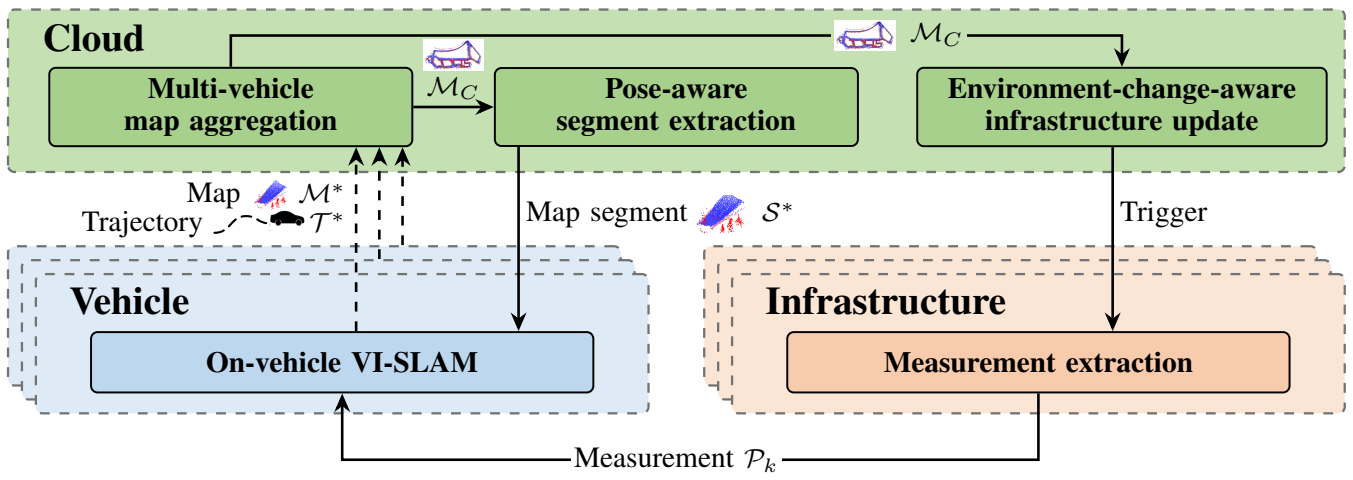}
    \resizebox{\columnwidth}{!}{%
    \begin{tikzpicture}[
      font=\footnotesize,
      >={Stealth[length=2mm,width=1.7mm]},
      region/.style={draw=black!55, dashed, rounded corners=2pt,
                     line width=0.7pt},
      module/.style={draw=black, rounded corners=2pt, line width=0.6pt,
                     align=center, font=\bfseries\small, inner sep=3pt},
      actor/.style={region, minimum width=6.6cm,
                    minimum height=1.5cm, inner sep=0pt},
      fl/.style={->, line width=0.8pt},
      annotation/.style={font=\small, inner sep=1pt},
    ]
    \draw[region, fill=cloudBg] (0,3.55) rectangle (14.4,5.3);
    \node[anchor=west, font=\bfseries\large] at (0.25,5.0) {Cloud};
    \node[module, fill=cloudModule, text width=3.7cm, minimum height=0.8cm]
        (agg) at (2.4,4.25) {Multi-vehicle\\map aggregation};
    \node[module, fill=cloudModule, text width=3.7cm, minimum height=0.8cm]
        (seg) at (7.2,4.25) {Pose-aware\\segment extraction};
    \node[module, fill=cloudModule, text width=4.2cm, minimum height=0.8cm]
        (chg) at (12.0,4.25) {Environment-change-aware\\infrastructure update};
    \draw[fl] (agg.east) -- (seg.west)
        node[midway, above=1pt, annotation, align=center] {\shortstack{%
          \cloudGlobalMapIcon\\[-1pt]
          {\footnotesize$\mathcal{M}_C$}}};
    \draw[fl] (agg.north) -- (2.4,5.02) -- (12.0,5.02) -- (chg.north);
    \node[annotation, fill=cloudBg] at (9.6,5.02) {%
      \cloudGlobalMapIcon\,
      {\footnotesize$\mathcal{M}_C$}};

    \foreach \shift/\layerName in {0.30/back,0.15/middle} {
      \node[actor, fill=cloudVehicleBg] (veh-\layerName)
          at ({3.6-\shift},{1.7+\shift}) {};
      \node[actor, fill=cloudInfraBg] at ({11.1-\shift},{1.7+\shift}) {};
    }
    \node[actor, fill=cloudVehicleBg] (veh) at (3.6,1.7) {};
    \node[actor, fill=cloudInfraBg] (infra) at (11.1,1.7) {};
    \node[anchor=west, font=\bfseries\large]
        at ([xshift=0.25cm,yshift=-0.3cm]veh.north west) {Vehicle};
    \node[anchor=west, font=\bfseries\large]
        at ([xshift=0.25cm,yshift=-0.3cm]infra.north west) {Infrastructure};
    \node[module, fill=cloudVehicleModule, text width=5.2cm, minimum height=0.65cm]
        (vslam) at (3.6,1.5) {On-vehicle VI-SLAM};
    \node[module, fill=cloudInfraModule, text width=5.2cm, minimum height=0.65cm]
        (extract) at (11.1,1.5) {Measurement extraction};
    \draw[fl, dashed] ([xshift=0.15cm]vslam.north) -- ([xshift=1.35cm]agg.south);
    \draw[fl, dashed] ([xshift=0.55cm]veh-middle.north) -- ([xshift=1.6cm]agg.south);
    \draw[fl, dashed] ([xshift=0.95cm]veh-back.north) -- ([xshift=1.85cm]agg.south);
    \node[annotation, anchor=east, align=right] at (3.68,3.15) {\shortstack[r]{%
      Map \cloudMapIcon\,{\footnotesize$\Minit^*$}\\[-3pt]
      Trajectory \cloudTrajectoryIcon\,{\footnotesize$\Tinit^*$}}};
    \draw[fl] ([xshift=-1.7cm]seg.south) -- ([xshift=1.9cm]vslam.north);
    \node[annotation, anchor=west] at (5.54,3.1) {Map segment
      \cloudSegmentIcon\,
      {\footnotesize$\mathcal{S}^*$}};
    \draw[fl] ([xshift=-0.1cm]chg.south) -- ([xshift=0.8cm]extract.north);
    \node[annotation, anchor=west] at (11.94,3.1) {Trigger};
    \draw[fl] (extract.south) -- (11.1,0.45) -- (3.6,0.45) -- (vslam.south);
    \node[annotation, fill=white] at (7.2,0.45) {Measurement {\footnotesize$\Pinf$}};
    \end{tikzpicture}}
    \caption{\textcolor{black}{The cloud-assisted architecture. \proofrev{The cloud aggregates vehicle maps and extracts pose-aware segments as backup references for on-vehicle map correction. It also detects environmental changes and triggers infrastructure measurement updates.}}}
    \label{fig:cloud_arch}
    \vspace{-0.8em}
\end{figure}

Fig.~\ref{fig:cloud_arch} \proofrev{shows the architecture}, which adds three cloud-side modules. The \textit{multi-vehicle map aggregation} (Sec.~\ref{subsec:cloud_map_aggregation}) module merges uploaded maps into a single cloud map $\mathcal{M}_C$ in a common world coordinate frame, augmenting each point with a source-direction vector that records its observation perspective. The \textit{pose-aware segment extraction} (Sec.~\ref{subsec:cloud_segment_extraction}) module retrieves a compact subset of $\mathcal{M}_C$ that matches the vehicle's current position and viewpoint under a bandwidth budget. \proofrev{This segment serves as a reference for correcting the vehicle's local map through V-I alignment.} The \textit{environment-change-aware infrastructure update} (Sec.~\ref{subsec:cloud_infra_update}) module detects structural changes across \proofrev{uploaded maps} and triggers the corresponding infrastructure node to refresh its measurement.

\subsection{Multi-vehicle Map Aggregation}
\label{subsec:cloud_map_aggregation}

Each vehicle, upon completing its trip, uploads the globally corrected outputs of its on-vehicle pipeline (Sec.~\ref{sec:system_design}): the corrected feature-point map $\Minit_l^*$, trajectory $\Tinit_l^*$, and visibility relationship $\mathcal{C}_l$, with $l$ indexing the vehicle. \proofrev{Because the infrastructure references are expressed in a common world coordinate frame, the corrected maps and trajectories share this frame. The cloud can therefore aggregate the uploaded maps without additional inter-vehicle registration or cross-trajectory feature matching.}

The cloud merges the uploaded points on a voxel grid in the shared frame. Within a voxel, contributions from vehicles with similar driving directions are collapsed into a single point at their mean, suppressing redundancy and averaging out per-point noise. Contributions from vehicles with \proofrev{very} different driving directions are retained separately, since their camera perspectives can capture different structural faces of the same object (e.g., the two sides of a median barrier observed from opposing lanes), producing planar features with distinct normals that cannot be averaged. Each retained point $j$ carries a \textit{source-direction vector} $\mathbf{e}_j \in \mathbb{R}^3$, computed as the unit driving direction of the poses in $\mathcal{C}_l$ that observed it; for a merged same-direction point, $\mathbf{e}_j$ is the mean of the contributing directions.

After merging, the cloud estimates a planar feature for every surviving point using the tangent-plane fitting. The cloud map is formally defined as
\begin{equation}
\label{eq:cloud_map}
\mathcal{M}_C = \left\{ \left( \mathbf{m}_j^C, \, \mathbf{n}_j^C, \, \mathbf{q}_j^C, \, \mathbf{e}_j \right) \right\}_{j=1}^{|\mathcal{M}_C|}
\,,
\end{equation}
where $\mathbf{m}_j^C \in \mathbb{R}^3$ is the point coordinate and $(\mathbf{n}_j^C, \mathbf{q}_j^C)$ its normal and plane center. Alongside $\mathcal{M}_C$, the cloud maintains the aggregated trajectory set $\mathcal{T}_C = \bigcup_{l} \Tinit_l^*$ and visibility relation $\mathcal{C}_C = \bigcup_{l} \mathcal{C}_l$, indexing which historical pose observed which point.

\subsection{Pose-aware Segment Extraction}
\label{subsec:cloud_segment_extraction}

When a trajectory segment lacks a valid infrastructure-based correction, the vehicle requests a backup reference from the cloud. Transmitting the whole $\mathcal{M}_C$ is infeasible given V2X bandwidth, so the cloud returns only the subset of $\mathcal{M}_C$ relevant to the vehicle's current state. Given the vehicle's local trajectory $\mathcal{T}_v$ and driving direction $\mathbf{d}_v$, the cloud identifies historical poses in $\mathcal{T}_C$ that match the vehicle's position and viewpoint, and uses $\mathcal{C}_C$ to look up the \proofrev{map points} observed from those poses. \proofrev{Our goal is to select the map segment that provides a high-quality reference for V-I alignment.} Two properties determine the quality of the resulting point-plane matching in V-I alignment's geometry constraint (Sec.~\ref{subsec:vi_alignment}): spatial coverage and perspective consistency.

\noindent\textbf{Spatial coverage.} A candidate segment $\mathcal{S} \subseteq \mathcal{M}_C$ should cover the road region the vehicle is traversing. Because the vehicle has been running uncorrected, $\mathcal{T}_v$ itself carries accumulated drift, so a search centered at $\mathcal{T}_v$ can miss the true region. Let $d$ be the distance since the last successful correction and $\eta$ the nominal drift rate, the cloud inflates the search by $\epsilon = \eta \cdot d$, forming the tube $\hat{\mathcal{R}}_\epsilon$ around $\mathcal{T}_v$. The coverage score $f_\text{cov}(\mathcal{S}, \hat{\mathcal{R}}_\epsilon)$ is the fraction of the query region $\hat{\mathcal{R}}_\epsilon$ that lies within a matching radius of the points of $\mathcal{S}$, i.e., how completely $\mathcal{S}$ covers the region the vehicle is traversing.

\noindent\textbf{Perspective consistency.} A candidate segment $\mathcal{S}$ is preferred when its source-direction vectors align with $\mathbf{d}_v$, so the planar features in $\mathcal{S}$ describe the structural faces the vehicle is currently observing. We quantify this with a cosine score:
\begin{equation}
\label{eq:f_per}
f_\text{per}(\mathcal{S}, \mathbf{d}_v) = \frac{1}{|\mathcal{S}|} \sum_{\mathbf{m}_j^C \in \mathcal{S}} \max\!\left(0,\, \frac{\mathbf{e}_j \cdot \mathbf{d}_v}{\|\mathbf{e}_j\|\,\|\mathbf{d}_v\|}\right)
\,,
\end{equation}
where $\max$ clips points whose source direction is orthogonal to or opposite of $\mathbf{d}_v$. \proofrev{A higher $f_\text{per}$ indicates greater viewpoint consistency between the vehicle's current local map and the candidate cloud segment. This consistency supports more accurate point-plane matching.}

\noindent\textbf{Segment selection.} The cloud combines the two scores under a transmission budget:
\begin{equation}
\label{eq:segment_selection}
\mathcal{S}^* = \arg\max_{\mathcal{S} \subseteq \mathcal{M}_C} \; \alpha \cdot f_\text{cov}(\mathcal{S}, \hat{\mathcal{R}}_\epsilon) + \beta \cdot f_\text{per}(\mathcal{S}, \mathbf{d}_v) \quad \text{s.t.} \quad |\mathcal{S}| \leq B
\,,
\end{equation}
where $\alpha, \beta$ are weighting coefficients and $B$ is a size cap derived from the available cloud-to-vehicle throughput, so $\mathcal{S}^*$ is delivered within acceptable latency. Candidates are generated by a fixed-stride sliding window over $\mathcal{T}_C$, each window inducing one candidate through $\mathcal{C}_C$, whose number is linear in $|\mathcal{T}_C|$. Therefore, Eqn.~\ref{eq:segment_selection} can be solved efficiently.

The selected $\mathcal{S}^*$ is returned in exactly the format of the infrastructure measurement \Pinf, so the on-vehicle V-I alignment module consumes it as a drop-in replacement for \Pinf without modification. In particular, as cloud points derive from vehicle-side visual features rather than direct LiDAR measurement, their precision is generally lower than that of \Pinf. Therefore, the cloud segment is used only when an infrastructure reference is unavailable, fails to align, or yields a low-confidence alignment, preserving infrastructure-first error correction while filling the remaining gaps via the cloud. Moreover, a correction produced from a cloud segment is fused only when it is consistent with the odometry-propagated pose within a validation gate; a correction \proofrev{falling outside} the gate is discarded, preventing a corrupted cloud record from overriding a healthy \proofrev{local mapping trajectory estimate}.

\begin{figure*}[t!]
    \color{black}
    \begin{minipage}[t]{0.99\linewidth}
    \centering
        \begin{subfigure}[b]{0.233\linewidth}
            \includegraphics[trim={10 440 660 10},clip, width=1 \linewidth]{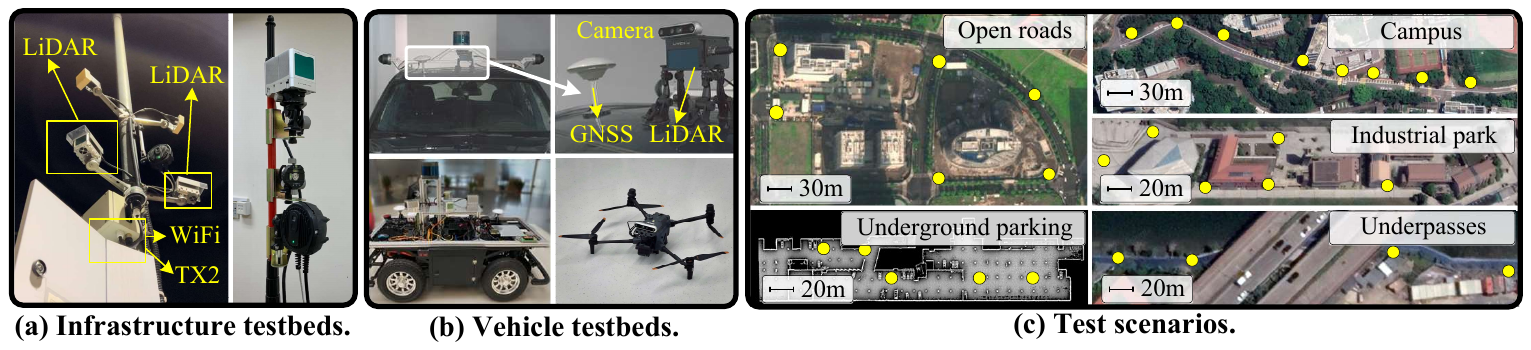}
            \vspace{-1.5em}
            \caption{Infrastructure testbeds.}
            \label{fig:tesebed_infra}
        \end{subfigure}
        \hspace{-0.7em} 
        \begin{subfigure}[b]{0.247\linewidth}
            \includegraphics[trim={180 440 480 10},clip, width=1 \linewidth]{5_Testbed/testbed_v3.pdf}
            \vspace{-1.5em}
            \caption{Vehicle platforms.}
            \label{fig:tesebed_veh}
        \end{subfigure}
        \hspace{-0.4em} 
        \begin{subfigure}[b]{0.513\linewidth}
            \includegraphics[trim={365 440 100 10},clip, width=1 \linewidth]{5_Testbed/testbed_v3.pdf}
            \vspace{-1.5em}
            \caption{Test scenarios.}
            \label{fig:tesebed_scene}
        \end{subfigure}
    \end{minipage}
    \caption{Real-world testbeds deployed in diverse scenarios for data collection and system evaluation. The yellow dots denote infrastructure nodes.}
    \label{fig:testbed}
    \vspace{-1.8em}
\end{figure*}

\subsection{Environment-change-aware Infrastructure Update}
\label{subsec:cloud_infra_update}

As mentioned in Sec.~\ref{sec:infrastructure_measurement_extraction}, the infrastructure measurement \Pinf is extracted once and reused across V-I alignment events for all passing vehicles. The cached \Pinf becomes stale when the surrounding static structure changes (e.g., new construction or removed roadside objects), degrading subsequent V-I alignments. Since the cloud ingests vehicle uploads covering all infrastructure regions across trips, it can detect such changes and trigger the refreshing of \Pinf only when needed.

For an infrastructure node $k$ covering region $\mathcal{R}_k$, the cloud maintains a baseline subset $\mathcal{M}_C^k \subseteq \mathcal{M}_C$ aggregated from historical vehicle uploads within $\mathcal{R}_k$, and continuously assembles $\Delta\mathcal{M}^k$ as the fresh subset within $\mathcal{R}_k$ reconstructed from the most recent trips passing through it. Their discrepancy is measured by the bidirectional Chamfer distance:
\begin{equation}
\label{eq:chamfer}
\begin{split}
D_\text{ch}(\Delta\mathcal{M}^k, \mathcal{M}_C^k) = \frac{1}{|\Delta\mathcal{M}^k|} \sum_{\mathbf{m}_i \in \Delta\mathcal{M}^k} \min_{\mathbf{m}_j \in \mathcal{M}_C^k} \|\mathbf{m}_i - \mathbf{m}_j\| \\
+ \frac{1}{|\mathcal{M}_C^k|} \sum_{\mathbf{m}_j \in \mathcal{M}_C^k} \min_{\mathbf{m}_i \in \Delta\mathcal{M}^k} \|\mathbf{m}_j - \mathbf{m}_i\|
\,,
\end{split}
\end{equation}
which \proofrev{considers} both newly appearing and no-longer-observed structure. A $D_\text{ch}$ exceeding a threshold $\tau$ (calibrated from the vehicle-side noise floor) indicates that the static structure within $\mathcal{R}_k$ has evolved. Infrastructure node $k$ then re-runs its measurement extraction on the latest LiDAR scan to produce an updated \Pinf, and $\Delta\mathcal{M}^k$ is merged into $\mathcal{M}_C^k$ as the new baseline for subsequent comparisons.

\color{black}

\section{Testbed and Dataset}
\label{sec:testbed_and_dataset}

\noindent\textbf{Testbeds.}
\rev{We implement \sysname on real-world infrastructure and vehicle platforms for extensive data collection and evaluation.} \rev{Fig.~\ref{fig:testbed} presents our testbeds and experimental scenarios.} \rev{We install devices on existing lampposts or mobile poles as infrastructure nodes, as shown in Fig.~\ref{fig:testbed}(a).} \rev{Specifically, each infrastructure node is equipped with 1 or 2 Livox Horizon LiDARs~\cite{livox} mounted at a height of $3.5\,m$ capturing point clouds at 10 fps.} \rev{An NVIDIA TX2 and an 802.11ac WiFi router ($80\,$MHz bandwidth) are installed on each infrastructure node for computing and communication with vehicles, respectively.} \rev{As shown in Fig.~\ref{fig:testbed}(b), we employ three typical vehicle platforms (i.e., a test car, a robot car, and a drone) to evaluate \sysname in diverse application scenarios.} \revminor{Each vehicle testbed equips} a Realsense D455 camera~\cite{d455} with a built-in IMU. \rev{The camera captures images at 15 fps and the IMU's sampling rate is set to $200\,\text{Hz}$.} The on-vehicle computing/communication unit is a laptop with an AMD Ryzen $2.90\,\text{GHz}$ CPU and an NVIDIA RTX 2060 GPU. We note that the test vehicles are also equipped with a Livox HAP LiDAR~\cite{hap} and an Asense ins570d RTK-GNSS receiver~\cite{ins570d} for \revminor{groundtruth collection.} Specifically, we repeatedly scan the roads with LiDAR and merge the point clouds offline using an existing system~\cite{shan2020lio} as the ground-truth map. The ground-truth vehicle trajectory is obtained by aligning the point cloud frames captured by the LiDAR with the ground-truth map. \textcolor{black}{We deploy a desktop workstation as the cloud server, which communicates with the infrastructure nodes via wired Ethernet and with the vehicles via 5G cellular networks.}

\noindent\textbf{Real-world dataset.}
\rev{Existing datasets for visual SLAM~\cite{Geiger2012are, euroc, M2DGR, hilti} contain data from the vehicle's view only, which cannot be used to evaluate \sysname.} Therefore, we collect an extensive real-world dataset using our infrastructure and vehicle testbeds in \revminor{five typical scenarios,} as shown in Fig.~\ref{fig:testbed}(c). Table\ref{tab:dataset} details the data collected in each scenario. All these scenarios \revminor{pose challenges} to existing visual SLAM systems: (\rom{1}) There are few closed loops in the vehicle trajectories in the \revminor{open roads} and campus. (\rom{2}) The industrial park and underpasses have limited GNSS signal coverage (\revminor{$\sim60\%$}), which is completely absent in the underground parking facility. The average infrastructure coverage across all scenarios is around \revminor{$60\%$}. We quantify the infrastructure coverage by calculating the proportion of the vehicle's ground-truth trajectory positions within the infrastructure point cloud.
The inter-infrastructure node distance lies between $20\,m$ and $170\,m$. 
The vehicle’s average speed is $5\,m/s$ (up to $10\,m/s$) due to the speed limits in most test scenarios. In summary, our dataset covers a total of $17.6\,km$ of driving trajectories, including $137.3\,k$ image frames captured by vehicles and $55.2\,k$ point cloud frames from 44 infrastructure nodes. 
This research has been granted IRB approval.

\begin{table}[!t]
\centering
\caption{Summary of the \rev{real-world dataset} we \rev{collect, where ``GNSS"} represents the coverage of GNSS signals, and  ``Infra." represents infrastructure.}
\label{tab:dataset}

\resizebox{\linewidth}{!}{%

\begin{tabular}{cccccc}
\hline\hline
Scenario             &  \makecell{Trajectory \vspace{-0.2em} \\ length}  & Images & \rev{GNSS} & \makecell{Infra. nodes \rev{/} \vspace{-0.2em} \\ \rev{Coverage} } & \rev{\makecell{Inter-infra. \vspace{-0.2em} \\ distance}} \\ \hline
Open roads           & $6.6\,km$        &  $45.1\, k$     & \textasciitilde 90\%         & 13 \revminor{/ 47\%}  & \revminor{$50\,m$\textasciitilde  $170\,m$}    \\
Campus              & $1.3\,km$        &  $15.4\,k$     & \textasciitilde 80\%         & 8 \revminor{/ 55\%}  & \revminor{$50\,m$\textasciitilde  $80\,m$}    \\
Industrial park           & $5.9\,km$        &  $40.2\,k$           & \textasciitilde 60\%         & 9 \revminor{/ 64\%}  & \revminor{$30\,m$\textasciitilde  $80\,m$}    \\
Underpasses         & $0.4\,km$        &  $3.6\,k$     & \textasciitilde 60\%         & 4 \revminor{/ 58\%}  & \revminor{$50\,m$\textasciitilde  $70\,m$}    \\
Underground parking        & $3.4\,km$        &  $33.0\,k$             & 0\%          & 10 \revminor{/ 65\%}  & \revminor{$20\,m$\textasciitilde  $100\,m$}    \\
\hline\hline
\end{tabular}%
\vspace{-1em}
}

\vspace{-1.5em}
\end{table}

\section{Evaluation}
\label{sec:evaluation}

\subsection{Evaluation Methodology}

\subsubcompact{Implementation details}
\rev{On the infrastructure side, we conduct static scene extraction (r.f. Sec.~\ref{sec:infrastructure_measurement_extraction}) every 10 minutes utilizing a 5-second accumulated point cloud, in which the voxel grid size is set to $0.5\,m$.} \rev{On the vehicle side, we set the maximum number of tracked features per image to 1,000 during local map construction, following the settings of existing visual SLAM algorithms~\cite{geneva2020openvins, campos2021orb, cao2022gvins}.} \rev{The 3D feature points beyond $30\,m$ from the camera are discarded due to the significant depth estimation errors.} \rev{Therefore, the length of the local map segment used for the V-I alignment is also set to $30\,m$. }

\subsubcompact{Evaluation metrics} 
We employ the average positioning error (APE) and the average rotation error (ARE) to quantify the errors between the estimated vehicle trajectory and the groundtruth. Specifically, APE quantifies the translational error as: \rev{$ APE = \frac{1}{n} \sum^n_i{ \Big\lVert E_t \left( trans(\mathbf{T^{est}_i}), trans(\mathbf{T^{gt}_i}) \right) \Big\rVert }  $}, where n denotes the frame number. \rev{ARE measures the rotational error as: $ ARE = \frac{1}{n} \sum^n_i{ \Big\lVert E_r \left( rot(\mathbf{T^{est}_i}), rot(\mathbf{T^{gt}_i}) \right) \Big\rVert } $.} We also adopt the relative trajectory error (RTE) from the KITTI benchmark~\cite{Geiger2012are} to measure the proportion of trajectory drift over time. \rev{To evaluate the accuracy of the constructed 3D map, we adopt Chamfer distance (CD), which quantifies the difference between the constructed 3D feature point map $X$ and the ground-truth map $Y$ as: $CD(X,Y) = \sum_{x \in X} \operatorname*{min}_{y \in Y} ||x -y||^2_2 + \sum_{y \in Y} \operatorname*{min}_{x \in X} ||x-y||^2_2$.} \rev{A larger CD indicates larger map errors.}

\subsubcompact{Baselines}
We implement three state-of-the-art visual SLAM algorithms as baselines. OpenVINS~\cite{geneva2020openvins} is a conventional local mapping framework without error minimization. ORB-SLAM3~\cite{campos2021orb} and GVINS~\cite{cao2022gvins} employ loop-closures and GNSS locations as global constraints to correct the cumulative drift, respectively. \sysname can incorporate all these algorithms within the local map construction module. However, due to the diverse GNSS coverage across different test scenarios, we adopt ORB-SLAM3 in \sysname's implementation for evaluation unless otherwise noted.

\begin{figure}[!t]
    \centering
    \includegraphics[width=0.96\linewidth]{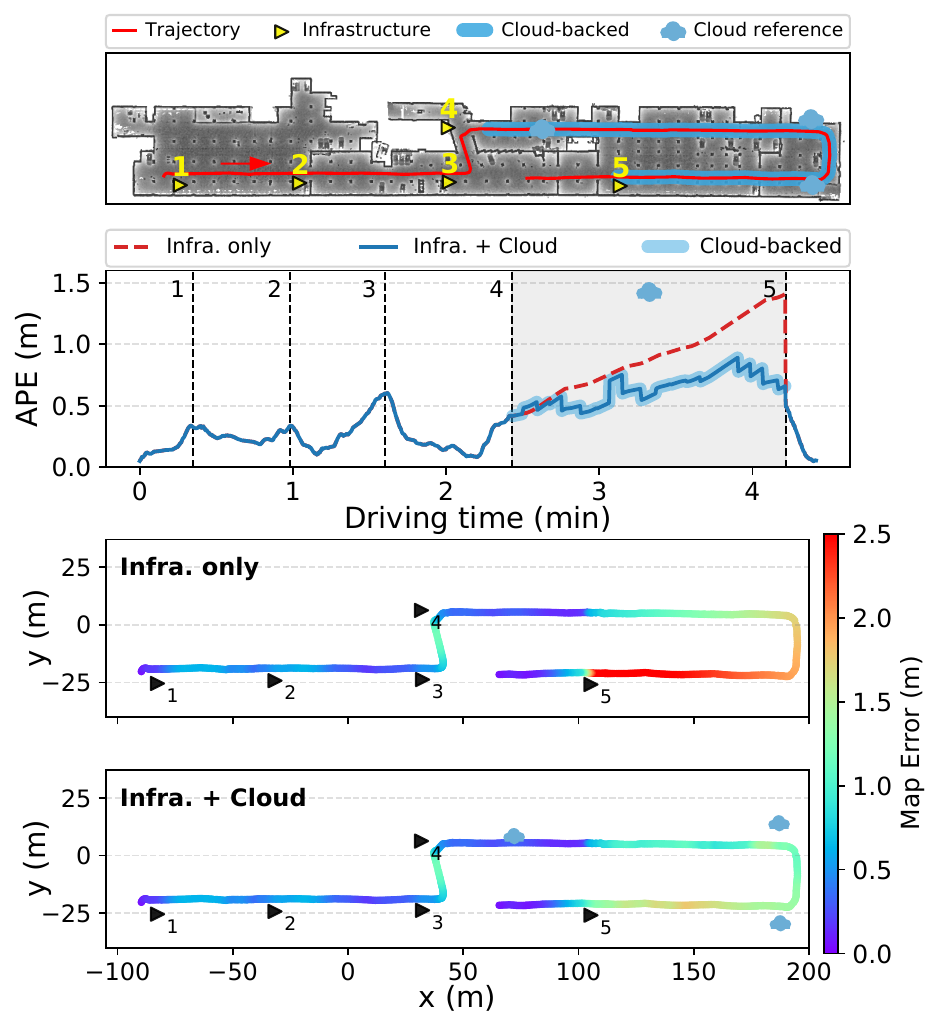}
    \vspace{-0.6em}
    \caption{\textcolor{black}{End-to-end performance in the underground parking garage with and without cloud references. The panels show, from top to bottom, the floor plan with reference locations, the APE comparison, and the APE-derived map error along the trajectory without and with the cloud.}}
    \label{fig:end2end}
    \vspace{-1.5em}
\end{figure}

\begin{table*}[htp!]
\centering
\caption{\rev{Localization accuracy comparison between} baseline algorithms and the \sysname implementations using these algorithms in the local map construction module. The unit of APE is meters.}
\label{tab:acc_traj}

\resizebox{0.98\textwidth}{!}{%
\begin{tabular}{c|cc|cc|cc|cc|cc||cc}

\hline \hline
\multirow{2}{*}{Method} &
  \multicolumn{2}{c|}{Open roads} &
  \multicolumn{2}{c|}{Campus} &
  \multicolumn{2}{c|}{Industrial park} &
  \multicolumn{2}{c|}{Underpasses} &
  \multicolumn{2}{c||}{Underground parking} &
  \multicolumn{2}{c}{\textbf{All Scenarios}} 
  \\ \cline{2-13} 
 &
  APE &
  RTE &
  APE &
  RTE &
  APE &
  RTE &
  APE &
  RTE &
  APE &
  RTE &
  APE &
  RTE \\ \hline
OpenVINS \cite{geneva2020openvins} &
  8.170 &
  3.54\% &
  10.406 &
  9.92\% &
  4.772 &
  1.48\% &
  11.30 &
  6.71\% &
  6.144 &
  3.37\% &
  8.158 &
  5.01\% \\
\textbf{OpenVINS + \sysname} &
  \textbf{0.355} &
  \textbf{1.46\%} &
  \textbf{0.493} &
  \textbf{3.93\%} &
  \textbf{0.380} &
  \textbf{0.60\%} &
  \textbf{0.347} &
  \textbf{3.04\%} &
  \textbf{0.294} &
  \textbf{0.71\%} &
  \textbf{0.373} &
  \textbf{1.94\%} \\
  \hline
ORB-SLAM3\cite{campos2021orb}  &
5.745 &
2.91\% &
2.646 &
2.45\% &
2.556 &
1.60\% &
3.568 &
3.85\% &
3.278 &
2.06\% &
3.558 &
2.58\% \\
\textbf{ORB-SLAM3 + \sysname}  &
  \textbf{\revminor{0.354}} &
  \textbf{\revminor{1.69\%}} &
  \textbf{\revminor{0.373}} &
  \textbf{\revminor{1.67\%}} &
  \textbf{\revminor{0.312}} &
  \textbf{\revminor{1.08\%}}&
  \textbf{\revminor{0.364}} &
  \textbf{\revminor{2.49\%}} &
  \textbf{\revminor{0.203}} &
  \textbf{\revminor{0.74\%}} &
  \textbf{\revminor{0.322}} &
  \textbf{\revminor{1.53\%}} \\
  \hline
GVINS \cite{cao2022gvins} &
2.456 &
3.37\% &
1.710 &
3.52\% &
3.505 &
2.41\% &
4.219 &
3.69\% &
4.059 &
2.78\% &
3.190 &
3.15\% \\

\textbf{GVINS + \sysname} &
  \textbf{0.403} &
  \textbf{2.30\%} &
  \textbf{0.354} &
  \textbf{2.38\%} &
  \textbf{0.325} &
  \textbf{0.65\%} &
  \textbf{0.340} &
  \textbf{3.13\%} &
  \textbf{0.249} &
  \textbf{0.42\%} &
  \textbf{0.335} &
  \textbf{1.77\%} \\ \hline \hline
  
\end{tabular}%
}

\vspace{-1.8em}
\end{table*}

\subsection{End-to-end System Performance}\label{sec:e2e_eval}
\label{subsec:eval_cloud_e2e}

\textcolor{black}{As discussed in Sec.~\ref{sec:testbed_and_dataset}, we collect data traces using the test vehicle and roadside infrastructure in diverse scenarios to evaluate the end-to-end system performance of \sysname. The detailed visualization can be found in the demo video at \videodemo. Fig.~\ref{fig:end2end} presents a trace-driven replay of a $450\,m$ driving track in an underground parking garage with $5$ infrastructure nodes. A $191\,m$ segment of the route has no infrastructure coverage, and the vehicle retrieves backup references from the aggregated cloud map at three positions within this segment. The top panel illustrates the floor plan, the driving trajectory, the infrastructure nodes, and the cloud-backed positions. The second panel compares the APE over time with and without the cloud layer. The vertical dashed lines mark the moments when the vehicle receives a global reference from an infrastructure node. As the vehicle moves away from a node, APE gradually increases due to cumulative drift. When the vehicle reaches the next node, \sysname swiftly corrects the trajectory and local map, resulting in a sharp reduction in localization error. In the segment without infrastructure coverage, the infra-only setting receives no correction, and the APE grows continuously to $1.41\,m$ before the next infrastructure node is reached. With the cloud, the vehicle retrieves backup references in this segment, keeping the APE under $0.89\,m$ (mean $0.64\,m$), which is consistent with the accuracy of the cloud segment evaluated in Sec.~\ref{subsec:eval_cloud_accuracy}. The bottom two panels show Map Error along the trajectory. Without the cloud, Map Error rises to $2.9\,m$ at the end of the uncovered segment and averages $1.84\,m$ within it. \proofrev{With cloud references providing additional corrections in the uncovered segment, the average Map Error decreases to $1.29\,m$, with $64\%$ of trajectory samples below $1\,m$.}}

\begin{figure}[t!]
    \centering
    \begin{minipage}[t]{0.485\linewidth}
        \centering
        \includegraphics[width=\linewidth]{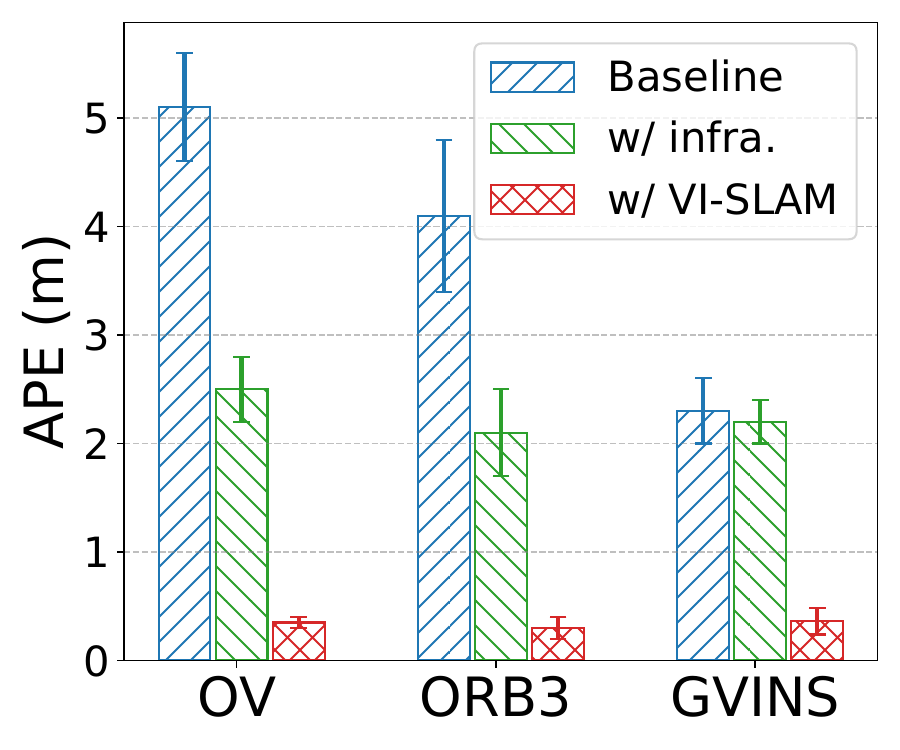}
        \caption{Benefits of \sysname framework exploiting global references.}
        \label{fig:slam_boost}
    \end{minipage}
    \hfill
    \begin{minipage}[t]{0.485\linewidth}
        \centering
        \includegraphics[width=\linewidth]{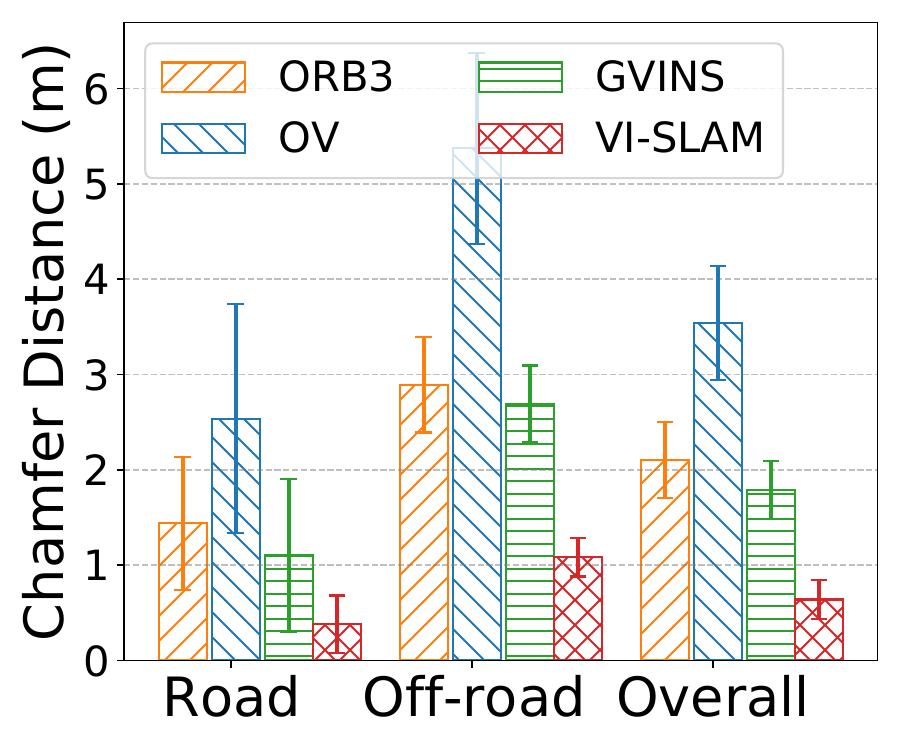}
        \caption{\rev{Map quality comparison of different methods.}}
        \label{fig:map_quality_bar}
    \end{minipage}
    \vspace{-1em}
\end{figure}

\begin{figure*}[t!]
    \centering
        \begin{subfigure}[b]{0.18\linewidth}
            \includegraphics[trim={0 0 0 0 },clip, width=1 \linewidth]{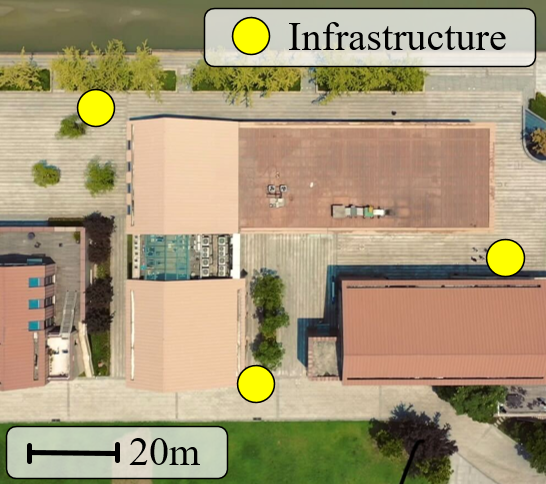}
            \vspace{-1.5em}
            \caption{A test scene.}
            \label{fig:vis_test_scene}
        \end{subfigure}
        \hfill 
        \begin{subfigure}[b]{0.18\linewidth}
            \includegraphics[trim={25 0 25 0 },clip, width=1 \linewidth]{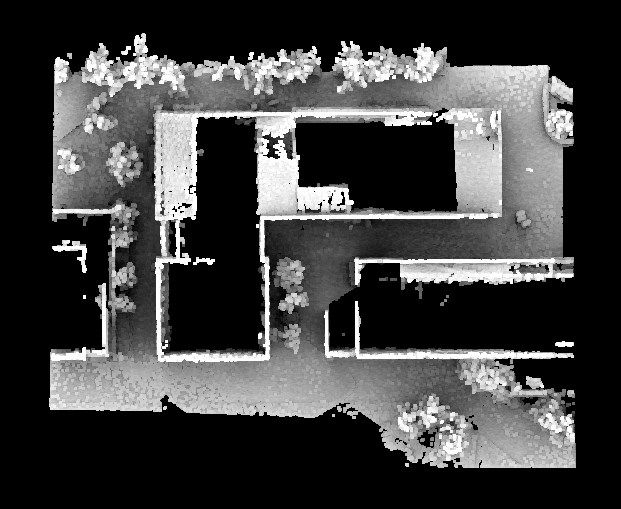}
            \vspace{-1.5em}
            \caption{Ground-truth map.}
            \label{fig:vis_gt_map}
        \end{subfigure}
        \hfill 
        \begin{subfigure}[b]{0.041\linewidth}
            \includegraphics[trim={0 0 0 0 },clip, width=1 \linewidth]{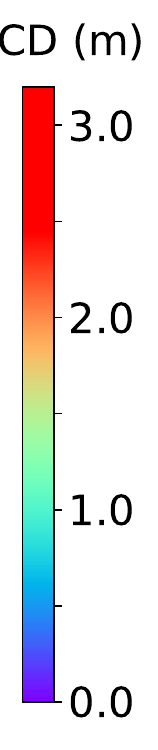}
            \vspace{-1.0em}
            \label{fig:vis_colorbar}
        \end{subfigure}
        \hspace{-0.2em} 
        \begin{subfigure}[b]{0.18\linewidth}
            \includegraphics[trim={20 40 80 40 },clip, width=1 \linewidth]{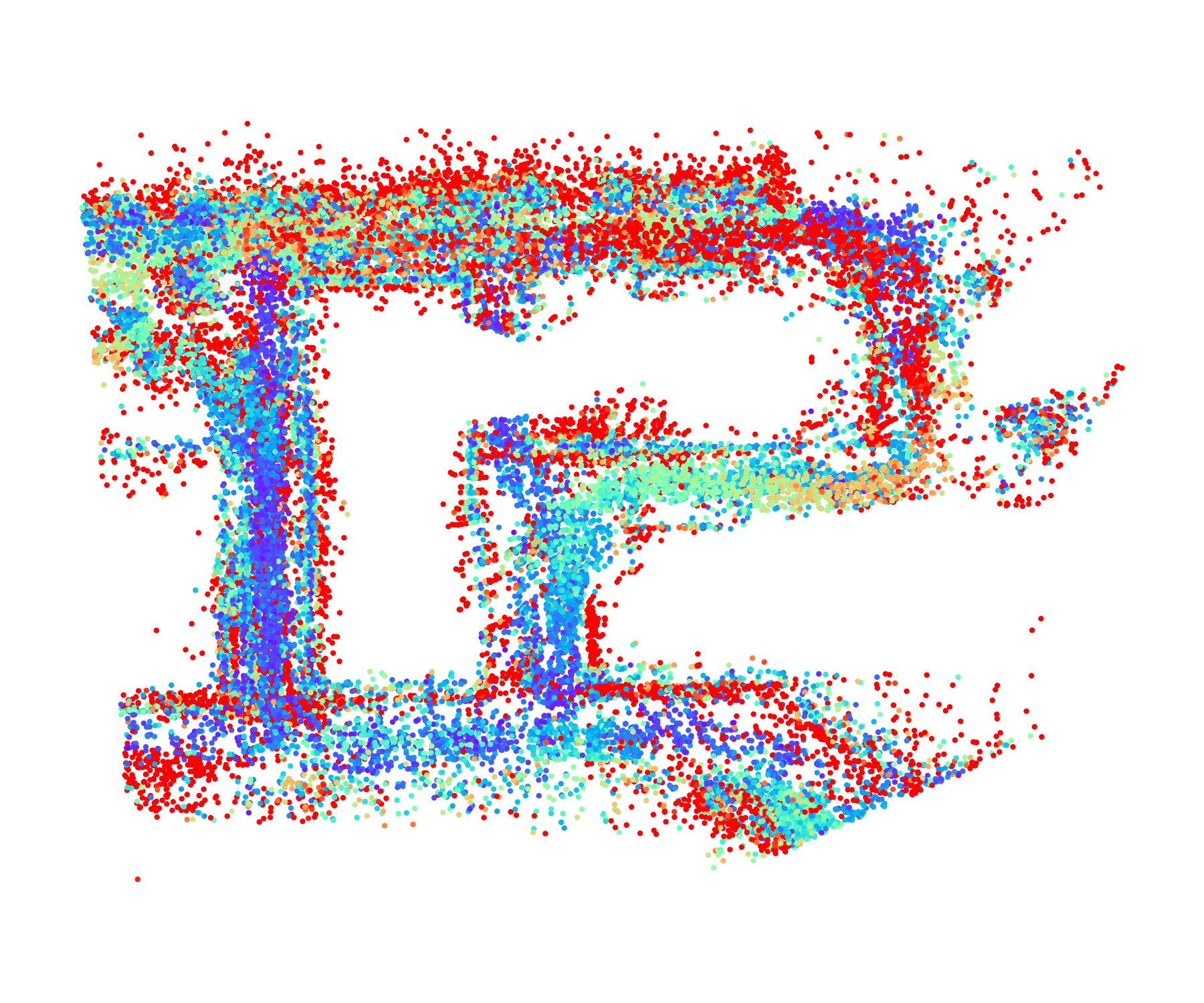}
            \vspace{-1.5em}
            \caption{ORB-SLAM3.}
            \label{fig:vis_orbslam3}
        \end{subfigure}
        \hspace{-0.2em} 
        \begin{subfigure}[b]{0.18\linewidth}
            \includegraphics[trim={20 40 80 40 },clip, width=1 \linewidth]{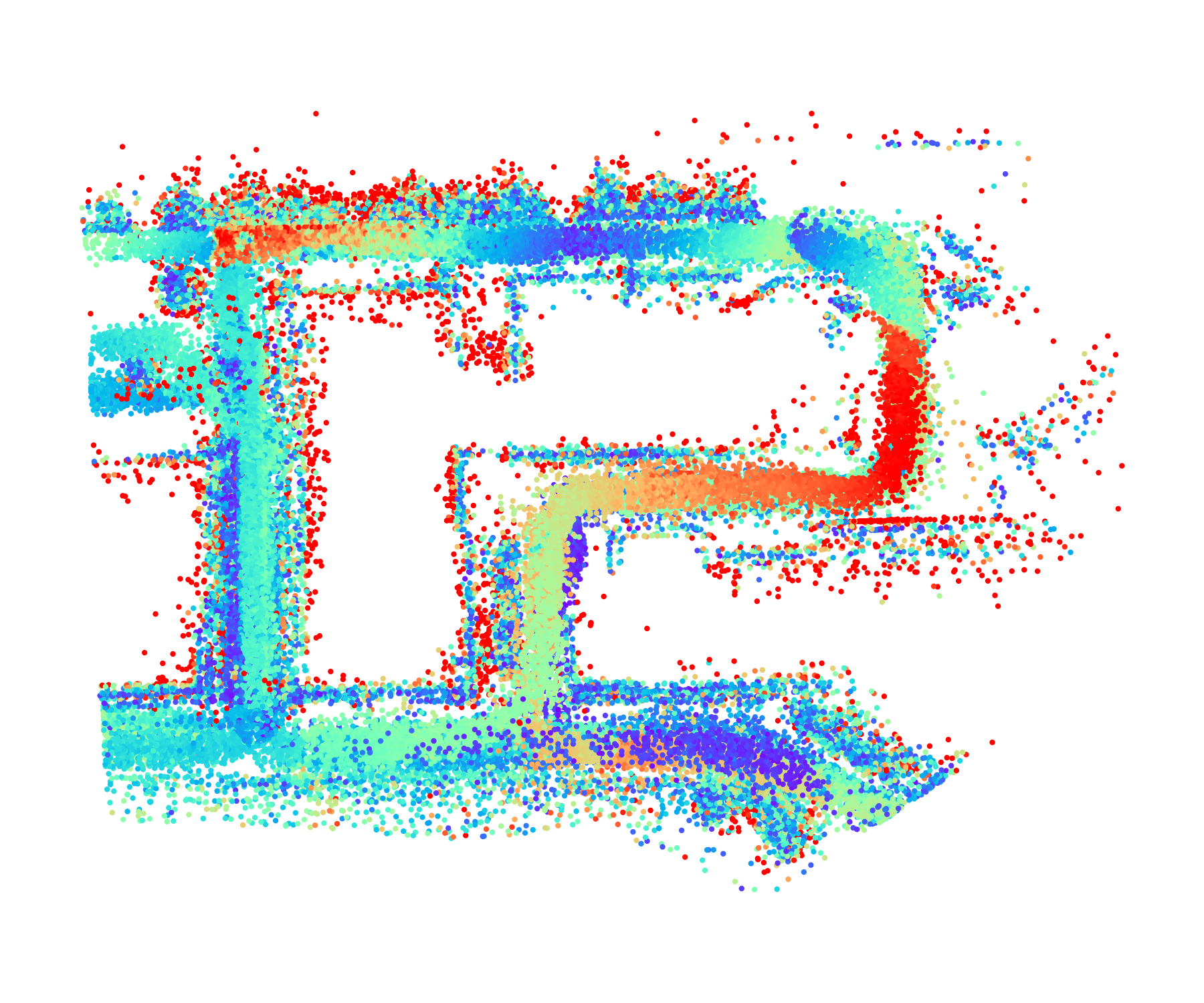}
            \vspace{-1.5em}
            \caption{GVINS.}
            \label{fig:vis_gvins}
        \end{subfigure}
        \hspace{-0.2em} 
        \begin{subfigure}[b]{0.18\linewidth}
            \includegraphics[trim={20 40 80 40 },clip, width=1 \linewidth]{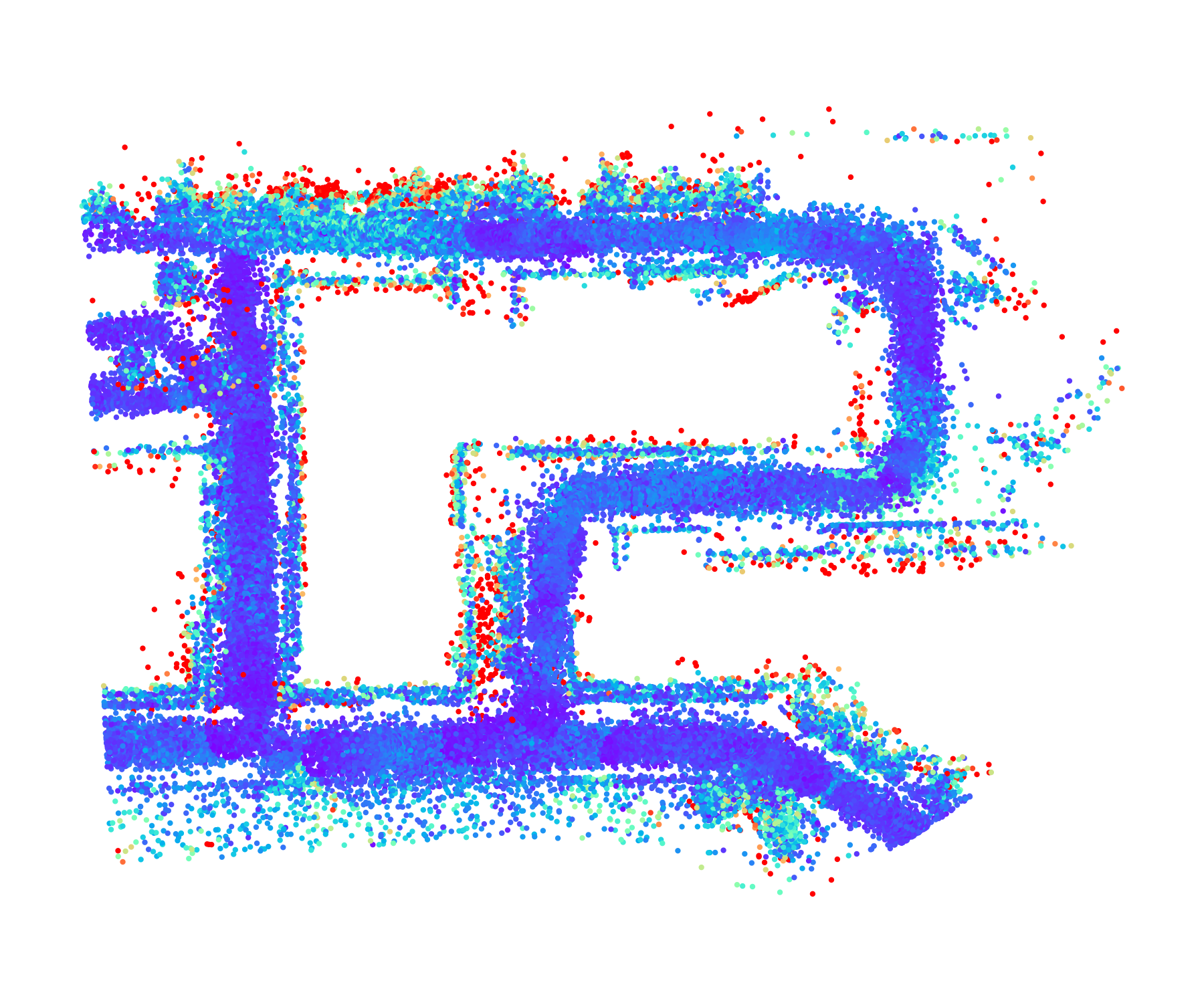}
            \vspace{-1.5em}
            \caption{VI-SLAM.}
            \label{fig:vis_vislam}
        \end{subfigure}
        
        \caption{\rev{3D map construction results of different methods in a real-world scene.}}
    \label{fig:map_quality}
    \vspace{-1.8em}
\end{figure*}

\subsection{Accuracy of \sysname}

\subsubcompact{Localization accuracy}
As mentioned in Sec.~\ref{sec:system_design}, \sysname tracks the vehicle by associating image frames to derive the vehicle trajectory. Therefore, the accuracy of the estimated trajectory indicates \sysname's continuous real-time localization performance. 
Table~\ref{tab:acc_traj} presents a comparison of trajectory accuracy between the baselines and \sysname implementations based on them across five testing scenarios. 
The results show that all \sysname implementations outperform the corresponding baseline algorithms. 
Specifically, OpenVINS exhibits substantial errors (i.e., over $8.1\,m$ on average) in all scenarios. ORB-SLAM3 and GVINS enhance accuracy by introducing global constraints but still have significant errors, especially in scenarios that lack loop paths (e.g., open roads and underpasses) and GNSS coverage (e.g., underground parking), respectively. In contrast, \sysname achieves an APE within $0.4\,m$ and an RTE within 2\% on average across all scenarios while demonstrating robustness to the algorithms used in the local map construction module.

Fig.~\ref{fig:slam_boost} shows a further evaluation of the benefits of the \sysname framework exploiting global references from roadside infrastructure. ``baseline" and ``\sysname" refer to the original baseline algorithms and the \sysname implementations using these algorithms in the local map construction module, respectively. ``w/ \revminor{infra." indicates} the \revminor{modified baseline algorithms,} which correct the \revminor{SLAM results} by \revminor{directly integrating} the references from the \revminor{infrastructure through a conventional point cloud registration method}~\cite{koide2021voxelized}. We can find that utilizing information from the infrastructure can improve the performance of the baseline algorithms. However, such improvements are minor for ORB-SLAM3 and GVINS, as they utilize loop detection and GNSS to correct some errors, respectively. In contrast, \sysname significantly outperforms ``w/ infra." across all three basic algorithm implementations, achieving over an \revminor{80}\% reduction in APE. This is because \sysname's elastic alignment approach overcomes the deformation in the local map, thereby significantly improving alignment accuracy. Moreover, the global map correction module of \sysname utilizes the alignment results to optimize both the historical map and the real-time localization results. We delve further into the performance of these two modules in Section~\ref{sec:micro_benchmarks}.

\subsubcompact{Map quality}
\rev{\sysname constructs a 3D feature point map, which can be shared with other vehicles or reused by various downstream applications, such as relocalization or path planning.} \rev{We assess the quality of this map by evaluating the accuracy of the map points' coordinates.} \rev{Fig.~\ref{fig:map_quality_bar} compares the CD between the map constructed by the baseline/\sysname and the ground truth map. }
\rev{ORB-SLAM3 and GVINS enhance the map quality compared to OpenVINS, while \sysname further significantly reduces the map error due to its more effective exploitation of the global references from the infrastructure and global map correction.} \rev{Specifically, the overall CD of \sysname is within $0.7\,m$, which is over 70\% and 60\% less than that of ORB-SLAM3 and GVINS, respectively.} \rev{Fig.~\ref{fig:map_quality} presents an example of map construction results of a test scene in an industrial park using two baselines and \sysname, where the color dots denote the error of the map points.} \rev{\proofrev{It shows that} the map constructed by \sysname displays substantially greater accuracy and consistency than those of the baselines, especially for structures around the road.} \rev{In particular, different downstream driving applications may focus on different structure components of the 3D map.} \rev{For instance, relocalization primarily utilizes off-road structures, while route planning concentrates on the road surface.} \rev{Therefore, we categorize map points into two groups (i.e., road surface and off-road structures) to evaluate the mapping performance on different map components.} \rev{The results in Fig.~\ref{fig:map_quality_bar}. reveal that \sysname outperforms the baselines in mapping both road and off-road structures, achieving less than $0.3\,m$ and $1\,m$ CD, respectively.}

\color{black}
\subsection{Accuracy of Cloud-assisted \sysname}
\label{subsec:eval_cloud_accuracy}

As discussed in Sec.~\ref{sec:cloud_design}, the infrastructure-based correction is not always available due to sparse deployment or low-confidence alignment. In such cases, the cloud layer provides backup global references by aggregating the corrected maps uploaded from prior trips. We evaluate the localization accuracy of cloud-assisted \sysname in three scenarios, i.e., an underground garage, an open road, and a campus. \proofrev{We make multiple traversals along different routes in the test scenarios and aggregate the uploaded maps into a cloud map.}

\begin{figure}[t!]
    \centering
    \begin{minipage}[t]{0.485\linewidth}
        \centering
        \includegraphics[width=\linewidth]{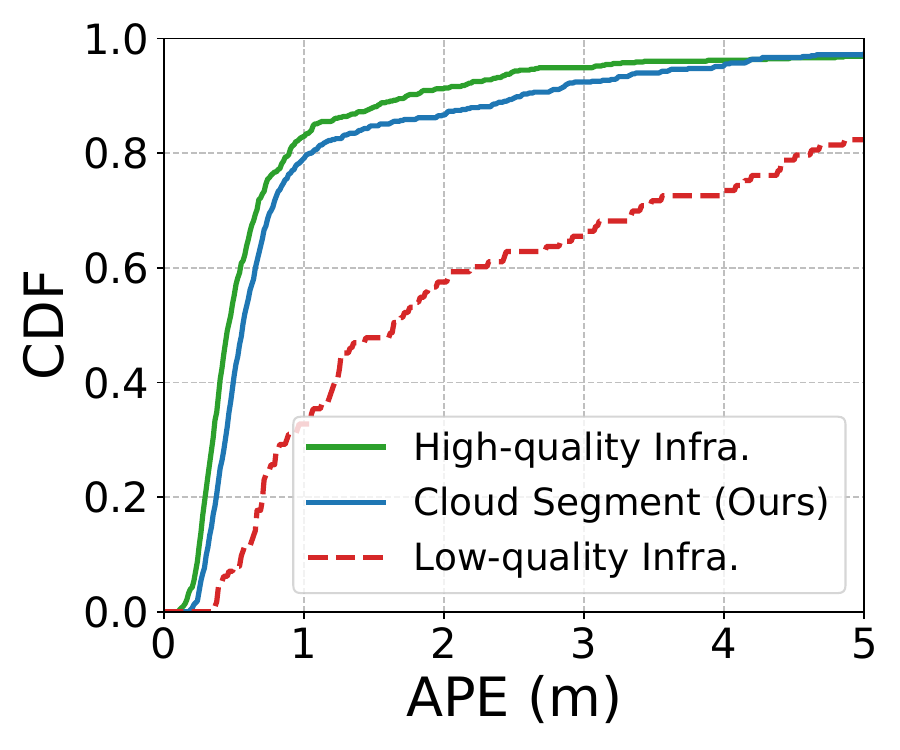}
        \caption{\textcolor{black}{Localization error when using infrastructure and cloud-based references.}}
        \label{fig:cloud_cdf}
    \end{minipage}
    \hfill
    \begin{minipage}[t]{0.485\linewidth}
        \centering
        \includegraphics[width=\linewidth]{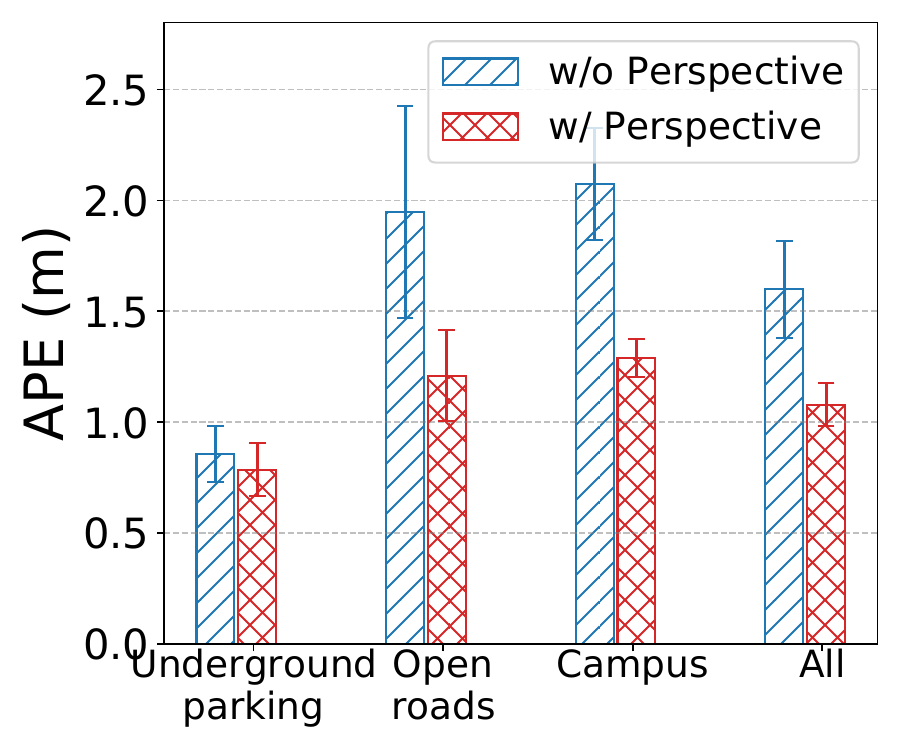}
        \caption{\textcolor{black}{Effect of perspective consistency in segment extraction on localization accuracy.}}
        \label{fig:cloud_perspective}
    \end{minipage}
    \vspace{-1em}
\end{figure}

Table~\ref{tab:cloud_segment} and Fig.~\ref{fig:cloud_cdf} compare the localization accuracy when the V-I alignment uses three different global references, i.e., \proofrev{low-quality infrastructure nodes observed at marginal viewing angles, high-quality infrastructure nodes with the best field-of-view overlap, and cloud segments extracted from the aggregated cloud map.} The results show that the low-quality infrastructure reference fails to produce a valid alignment in most cases, with an SR of $15\%$ and a median APE of $1.64\,m$. In contrast, the cloud segment achieves a median APE of $0.56\,m$ and an SR of $84\%$, which is comparable to the high-quality infrastructure reference (i.e., $0.46\,m$ and $94\%$). This is because the corrected local maps uploaded by prior vehicles preserve sufficient geometric detail to serve as accurate global references. The remaining failures mostly occur on the campus, where the cloud map is built from only a single prior trip and does not cover the entire route. Fig.~\ref{fig:cloud_perspective} examines the role of perspective consistency in segment extraction (Sec.~\ref{subsec:cloud_segment_extraction}). We keep the aggregated cloud map and segment-scoring procedure fixed and compare extraction with and without filtering opposing-direction points from the selected segment. Using perspective-consistent references reduces the mean APE by approximately $38\%$ on the open road and campus, and by $8\%$ in the underground garage. These results support using observation directions during extraction to exclude geometrically inconsistent references in this controlled setting.

\begin{table}[!t]
\caption{\textcolor{black}{Median APE ($m$) and registration success rate (SR) of the V-I alignment using different global references.}}
\centering
\resizebox{\linewidth}{!}{\begin{tabular}{l|cc|cc|cc|cc}
\hline\hline
\multirow{2}{*}{Reference} & \multicolumn{2}{c|}{Underground parking} & \multicolumn{2}{c|}{Open roads} & \multicolumn{2}{c|}{Campus} & \multicolumn{2}{c}{\textbf{All}} \\ \cline{2-9}
 & APE & SR & APE & SR & APE & SR & APE & SR \\ \hline
Low-quality Infra. & 1.34 & 23\% & 1.89 & 17\% & 2.93 & 2\% & 1.64 & 15\% \\
High-quality Infra. & 0.47 & 100\% & 0.51 & 93\% & 0.38 & 89\% & 0.46 & 94\% \\
\textbf{Cloud Segment (Ours)} & 0.61 & 100\% & 0.51 & 98\% & 0.60 & 35\% & 0.56 & 84\% \\
\hline\hline
\end{tabular}
}
\label{tab:cloud_segment}
\vspace{-1em}
\end{table}

\color{black}

\subsection{System Overhead}
\label{sec:system_overhead}

\begin{figure}[t!]
    \centering
    \includegraphics[width=\linewidth]{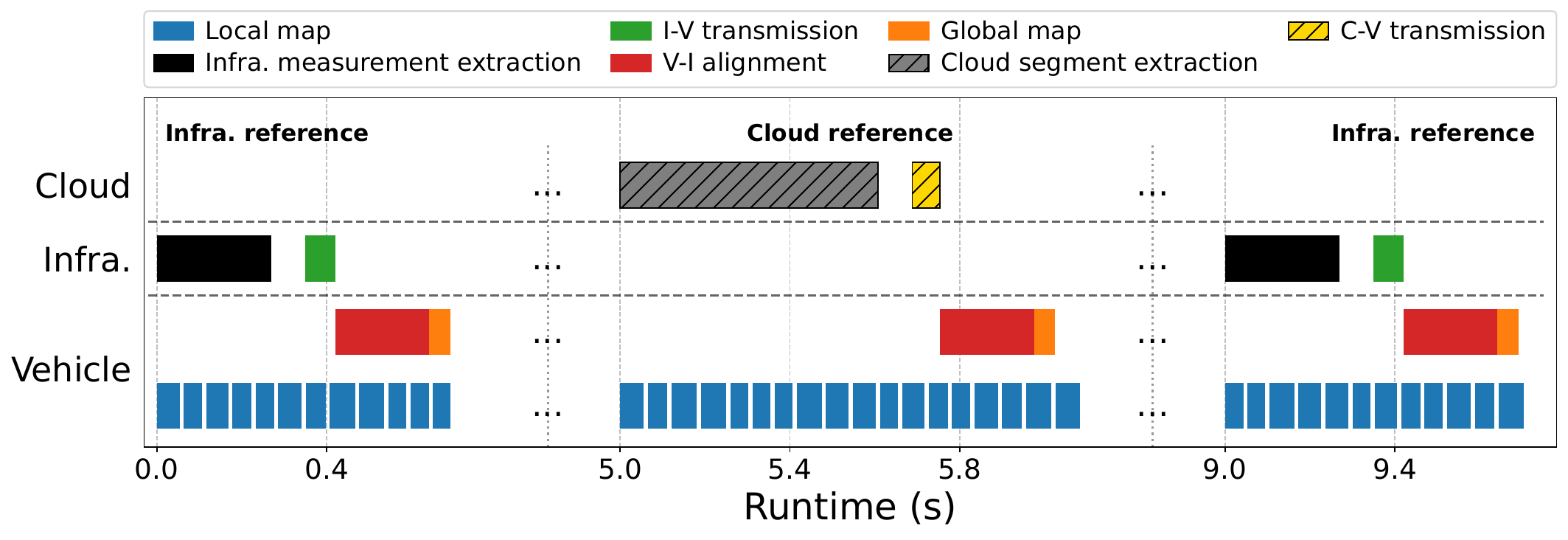}
    \vspace{-1.2em}
    \caption{\textcolor{black}{Execution sequence and latency of \sysname modules using infrastructure and cloud references.}}
    \label{fig:overhead_concurrent}
    \vspace{-1.5em}
\end{figure}

\subsubcompact{Module-level latency on the vehicle}
\rev{We measure the run-time latency of individual \sysname modules on the vehicle, the infrastructure, and the cloud.} \rev{Fig.~\ref{fig:overhead_concurrent} illustrates the execution sequence of the modules and their latency across three consecutive correction cycles, in which the global reference comes from an infrastructure node, from the cloud, and from an infrastructure node again.} \rev{The vehicle continuously executes only the local map construction task, incurring less than 60 milliseconds of delay per frame.} \textcolor{black}{When the vehicle receive a global reference from either an infrastructure node or the cloud, the V-I alignment and the global map correction are performed sequentially for one time, spending less than $300\,ms$ to complete the correction of vehicle trajectories and global maps.} \rev{These two modules are executed in parallel with the local map construction, so the local map construction is not blocked by the exploitation of global references, with the global map correction module optimizing the latest constructed map.} \rev{Therefore, \sysname enables high-frequency (i.e., over $15\,$Hz) vehicle localization and map updating while utilizing the references from the infrastructure and the cloud to improve accuracy.} 

\begin{table}[t!]
\centering
\caption{The average size and transmission time of the shared data. PC denotes ``point cloud", and SSM denotes ``static scene measurement". \textcolor{black}{The transmission time of the cloud segment is derived from its size and the link rate.}}
\label{tab:overhead_size}
\resizebox{\linewidth}{!}{%
\begin{tabular}{ccccc}
\hline \hline
Data Type    & Trans Mode & Sync & Size     & Time      \\ \hline
Raw PC            & \revminor{Streaming}        & Required              & 21.1 MB  & 3.93s \\
Downsampled PC    & \revminor{Streaming}        & Required              & 4.1 MB  & 0.78s  \\
\textbf{\sysname \revminor{SSM}} & \textbf{Single-shot}       & --            & \textbf{236.3 KB} & \textbf{0.04s}   \\
\textcolor{black}{\sysname cloud segment} & \textcolor{black}{Single-shot} & \textcolor{black}{--} & \textcolor{black}{389 KB} & \textcolor{black}{0.07s} \\ \hline \hline
\end{tabular}%
}
\vspace{-1em}
\end{table}

\subsubcompact{Communication overhead}
\rev{We also compare the communication overhead of \sysname with approaches that stream raw point cloud data or simply downsampled point clouds.} \rev{We measure the data transmission time using the testbed described in Sec.~\ref{sec:testbed_and_dataset}.} \rev{The average data volume and transmission time are shown in Table~\ref{tab:overhead_size}.} \rev{\sysname reduces the data transmission volume/time by over $90\times$ and $17\times$ compared with transmitting raw point cloud data and downsampled point clouds, respectively.} \rev{This is because directly sharing raw or downsampled point cloud data entails streaming the redundant information of the static scene across multiple point cloud frames and synchronizing time with the vehicle, which incurs significant overhead.} \rev{In contrast, \sysname filters out dynamic objects and further merges static points across a sequence of point cloud frames to obtain an extremely lightweight static scene measurement, which can be transmitted to the vehicle in a single-shot manner.} \rev{Therefore, \sysname can be deployed with a wide range of V2X networks that even have low communication bandwidth.}

\subsubcompact{Overhead of the cloud layer}
\textcolor{black}{As shown in Fig.~\ref{fig:overhead_concurrent}, the vehicle-side correction pipeline is the same regardless of whether the reference comes from the infrastructure or the cloud, since the cloud segment is delivered in the same planar-feature format as the infrastructure measurement. On the cloud side, the segment extraction from the aggregated cloud map takes $0.6\,s$, and the cloud-to-vehicle transmission takes $0.07\,s$ (Table~\ref{tab:overhead_size}). On the vehicle side, the V-I alignment and global map correction proceed with the same latency as when using an infrastructure reference (i.e., less than $300\,ms$). The segment extraction runs on the cloud server and off the vehicle's critical path, and the vehicle continues constructing its local map while waiting. A retrieved segment contains $389\,KB$ on average and is \proofrev{also} delivered in a single shot. The cloud layer adds no overhead to the driving phase. A vehicle uploads its corrected map only after its trip ends, and the cloud aggregates the upload into the cloud map offline in $2.5\,s$. The direction-aware aggregation further suppresses redundancy across trips, reducing the number of map points from $361$k to $223$k (i.e., by $38\%$) when merging two overlapping trips, so that the cloud map does not grow in proportion to the number of aggregated trips.}

\begin{figure*}[t!]
    \centering
    \begin{minipage}[t]{0.74\linewidth}
        \centering
            \begin{subfigure}[b]{0.32\linewidth}
                \includegraphics[trim={50 75 510 20 },clip, width=1 \linewidth]{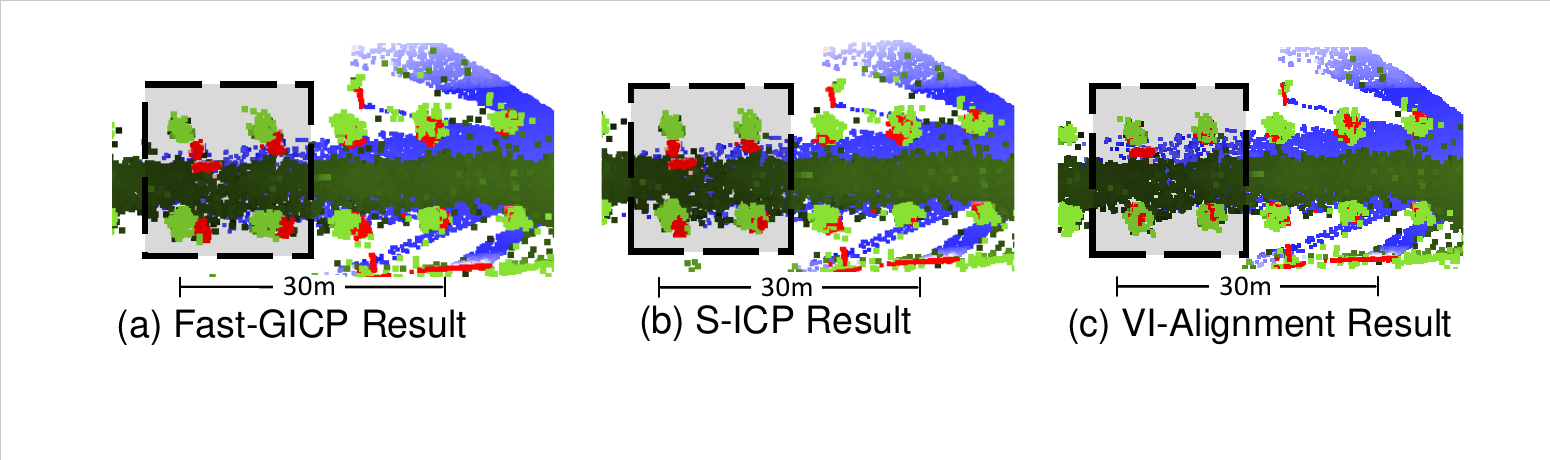}
                \vspace{-1.5em}
                \caption{Fast-GICP.}
                \label{fig:vis_vi_alignment_fast_gicp}
            \end{subfigure}
            \hfill
            \begin{subfigure}[b]{0.32\linewidth}
                \includegraphics[trim={280 75 280 20 },clip, width=1 \linewidth]{6_Evaluation/VIA_evaluation_v3.pdf}
                \vspace{-1.5em}
                \caption{S-ICP.}
                \label{fig:vis_vi_alignment_sicp}
            \end{subfigure}
            \hfill
            \begin{subfigure}[b]{0.32\linewidth}
                \includegraphics[trim={500 75 60 20},clip, width=1 \linewidth]{6_Evaluation/VIA_evaluation_v3.pdf}
                \vspace{-1.5em}
                \caption{\sysname.}
                \label{fig:vis_vi_alignment_vilam}
            \end{subfigure}
            \caption{\rev{Visualization of V-I alignment results of different methods.} \rev{The blue/red and green point clouds denote the global references and the local map, respectively.}}
    \label{fig:vis_vi_alignment}
    \end{minipage}
    \hfill
    \begin{minipage}[t]{0.24\linewidth}
        \centering
        \includegraphics[width=\linewidth]{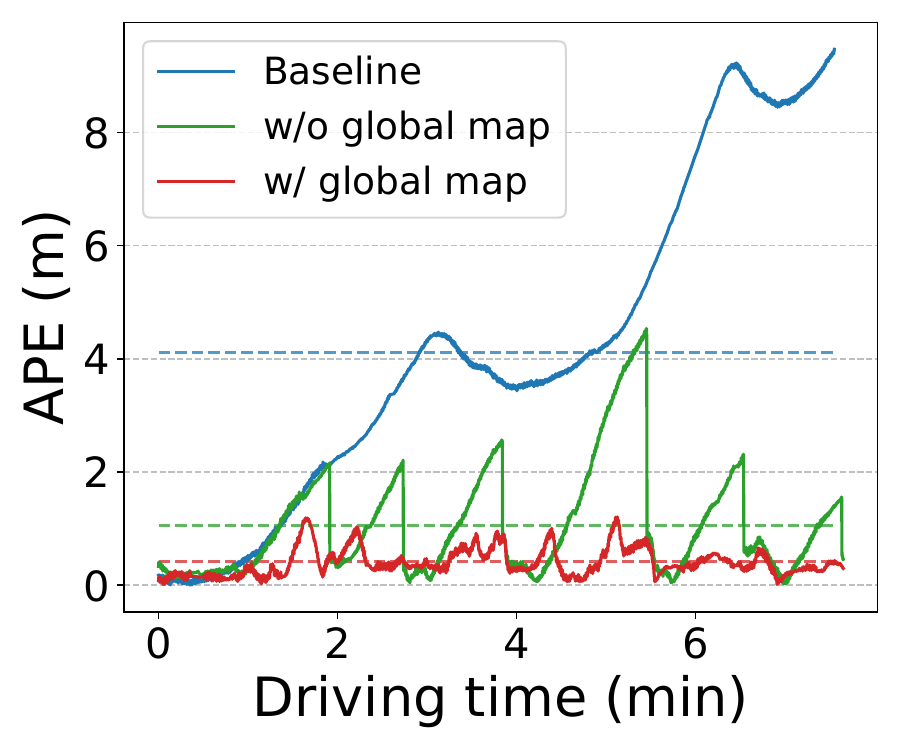}
        \caption{The benefits of the global map correction module.}
        \label{fig:ablation_global_map}
    \end{minipage}

    \vspace{-1.8em}
\end{figure*}

\begin{table}[t!]
\caption{\rev{V-I alignment performance comparison between \sysname and existing algorithms.}}

\resizebox{\linewidth}{!}{%

\begin{tabular}{c|c|c|c|c}
\hline\hline
Method   & Type                       & APE (m) & ARE (${}^\circ$) & Time (s) \\ \hline
CorrI2P \cite{ren2022corri2p} &         {I2P}                   &   1.74 $\pm$ 0.65      &   10.31 $\pm$ 2.29                &   2.98          \\ \hline
MAC \cite{zhang20233d}      &    \multirow{4}{*}{P2P}       &  1.57 $\pm$ 0.27    &    8.71  $\pm$ 2.36               &      0.65        \\ \cline{1-1} \cline{3-5} 
Fast-GICP \cite{koide2021voxelized}     &                            & 1.36 $\pm$ 0.34   &    9.07 $\pm$ 2.19             &      \textbf{0.13}         \\ \cline{1-1} \cline{3-5} 
S-ICP \cite{du2007extension} &     &   1.07 $\pm$ 0.39     &   7.39 $\pm$ 1.85               &     0.61         \\ \cline{1-1} \cline{3-5} 
\textbf{ \sysname }      &                            & \textbf{0.31 $\pm$ 0.08}   &    \textbf{2.29 $\pm$ 0.52}           &      0.24        \\ \hline\hline
\end{tabular}
}

\label{tab:registration}
\vspace{-1.5em}
\end{table}

\subsection{Micro Benchmarks}
\label{sec:micro_benchmarks}

\subsubcompact{Performance of V-I alignment}
\rev{We compare \sysname's V-I alignment performance with two types of baselines: (\rom{1}) Image-to-point (I2P) method: The image frames captured by the vehicle near the infrastructure are sequentially aligned with the global references.} \rev{(\rom{2}) Point-to-point (P2P) method: The 3D local map constructed by the vehicle is aligned with the global references through point cloud registration algorithms.} \rev{As shown in Table~\ref{tab:registration}, the I2P method (i.e., CorrI2~\cite{ren2022corri2p}) exhibits larger errors and overhead compared to P2P approaches due to the significant perspective difference makes directly matching corresponding features in the image and the point cloud extremely challenging.} \rev{Among the P2P approaches, MAC~\cite{zhang20233d} and Fast-GICP~\cite{koide2021voxelized} are based on a rigid-body assumption and thus struggle with deformations in the local map.} \rev{As shown in Fig.~\ref{fig:vis_vi_alignment}(a), there exists inconsistent offsets in the alignment result (i.e., in the gray box).} \rev{S-ICP~\cite{du2007extension} can only tolerate globally consistent deformation by introducing a scale factor into the registration model, which is insufficient to address the cumulative drift in the local map (see Fig.~\ref{fig:vis_vi_alignment}(b)).} \rev{In contrast, \sysname's elastic registration approach partitions the local map into fine-grained fragments, permitting each region of the local map to be separately aligned with the global references within a single optimization process (see Fig.~\ref{fig:vis_vi_alignment}(c)).} \rev{In summary, \sysname achieves a $0.31\,m$ error with a slightly larger overhead than the most efficient Fast-GICP algorithm.}

\subsubcompact{Performance of global map correction}
\rev{We evaluate the performance of the global map correction module by comparing the trajectory estimation accuracy of \sysname with the baseline algorithm (i.e., ORB-SLAM3) and \sysname without the global map correction module.} The results are shown in Fig.~\ref{fig:ablation_global_map}. \rev{ORB-SLAM3 shows a continuous increase in trajectory estimation errors due to the lack of global constraints.} \rev{Without the global map correction module, \sysname can only correct the trajectory near the infrastructure using the global references, resulting in significant errors when the gap between infrastructure nodes is large.} \rev{The global map correction module exploits the global references to optimize the trajectory and map outside the infrastructure coverage, enabling consistently accurate trajectory estimation with errors reliably kept within $1\,m$.}

\subsubcompact{Performance of cloud-assisted infrastructure update}

\begin{figure}[t!]
    \centering
    \includegraphics[width=\linewidth]{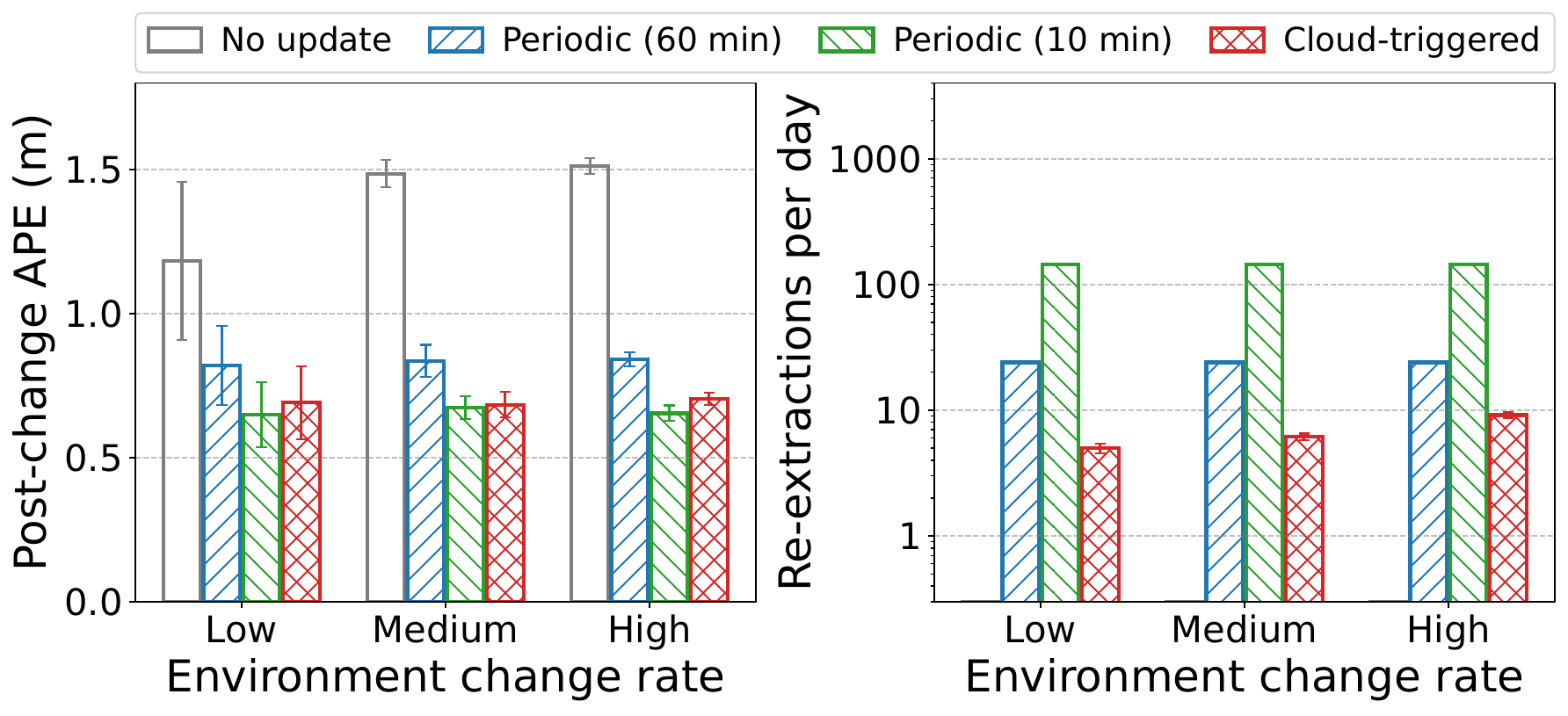}
    \vspace{-1.2em}
    \caption{\textcolor{black}{Accuracy and re-extraction overhead of different infrastructure update strategies.}}
    \label{fig:cloud_update}
    \vspace{-1.5em}
\end{figure}

\textcolor{black}{The infrastructure measurement is extracted once and reused for all passing vehicles, but becomes stale when the surrounding structure changes. The cloud detects such changes by comparing fresh vehicle uploads against the baseline cloud map (Sec.~\ref{subsec:cloud_infra_update}), and triggers re-extraction only when needed. Fig.~\ref{fig:cloud_update} compares four update strategies under different environment change rates. Without any update, the post-change APE rises to $1.2$--$1.5\,m$. The $10$-minute periodic update maintains the lowest APE (i.e., around $0.65\,m$) but requires $144$ re-extractions per day regardless of the actual change rate. The cloud-triggered strategy achieves comparable accuracy (i.e., $0.68$--$0.70\,m$) while requiring only $5$--$9$ re-extractions per day, adapting to the actual rate and reducing the overhead by $16$--$29\times$. The $60$-minute periodic strategy re-extracts $24$ times per day but still leaves the post-change APE above $0.8\,m$ due to the delay between a change and the next scheduled update. The detection runs offline on the uploaded maps and takes a few milliseconds per node.}

\subsection{System Robustness}
\label{sec:robustness}

\begin{figure}[t!]
    \centering
    \includegraphics[width=\linewidth]{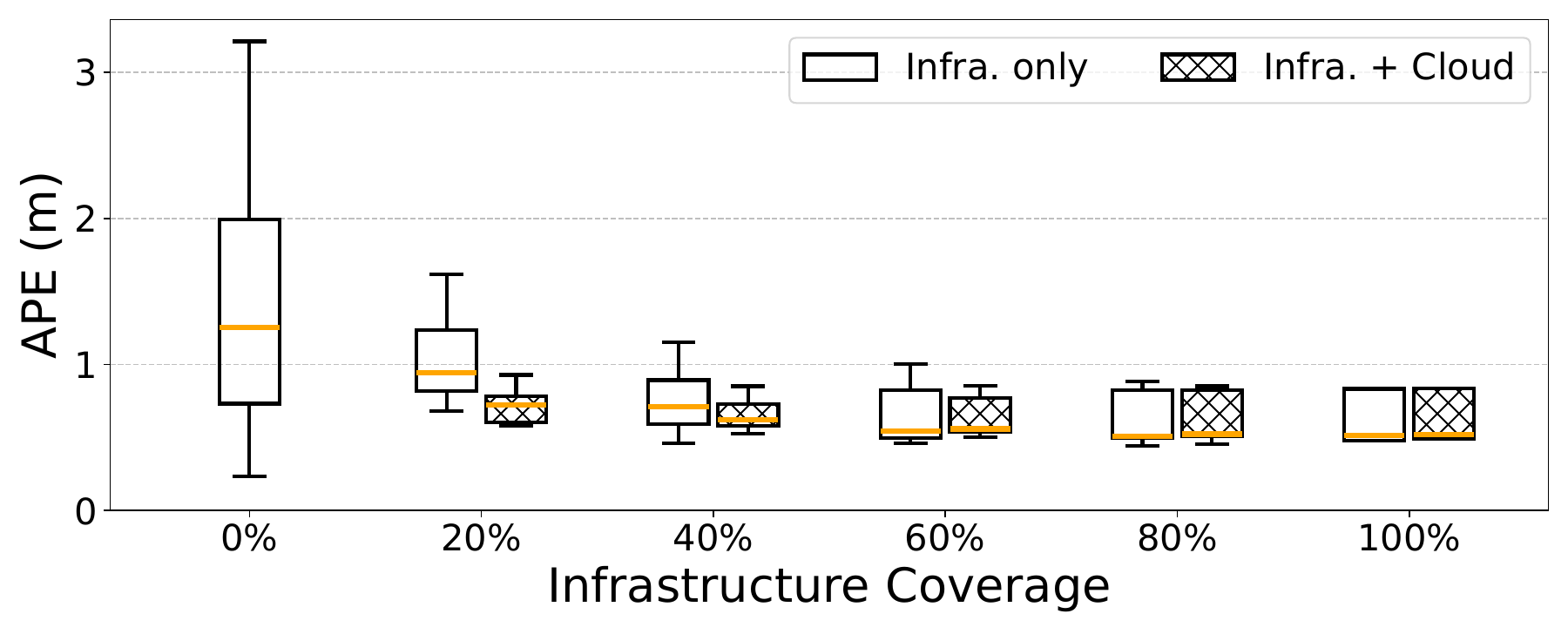}
    \vspace{-1.5em}
    \caption{\textcolor{black}{Localization error with and without the cloud under different infrastructure coverage.}}
    \label{fig:cloud_coverage}
    \vspace{-1.2em}
\end{figure}

\subsubcompact{Infrastructure Coverage}
\textcolor{black}{As observed in Sec.~\ref{sec:e2e_eval}, the localization accuracy of \sysname degrades when infrastructure coverage is low, since trajectory segments far from any node accumulate drift without correction. We evaluate the robustness under varying coverage by activating different fractions of the nodes along each route. Fig.~\ref{fig:cloud_coverage} compares the localization error between the infrastructure-only and cloud-assisted settings. The cloud provides the largest improvement under sparse infrastructure deployment. At $20\%$ coverage, the median APE decreases from $0.94\,m$ to $0.72\,m$; at $40\%$, it decreases from $0.71\,m$ to $0.62\,m$. As infrastructure coverage increases, the accuracy gap narrows, and the two settings approach similar APE. Where substantial road segments still lack infrastructure coverage, cloud references can improve accuracy by correcting drift accumulated in those segments.}

\begin{figure}[t!]
    \centering
    \begin{minipage}[t]{0.485\linewidth}
        \centering
        
        \includegraphics[width=\linewidth]{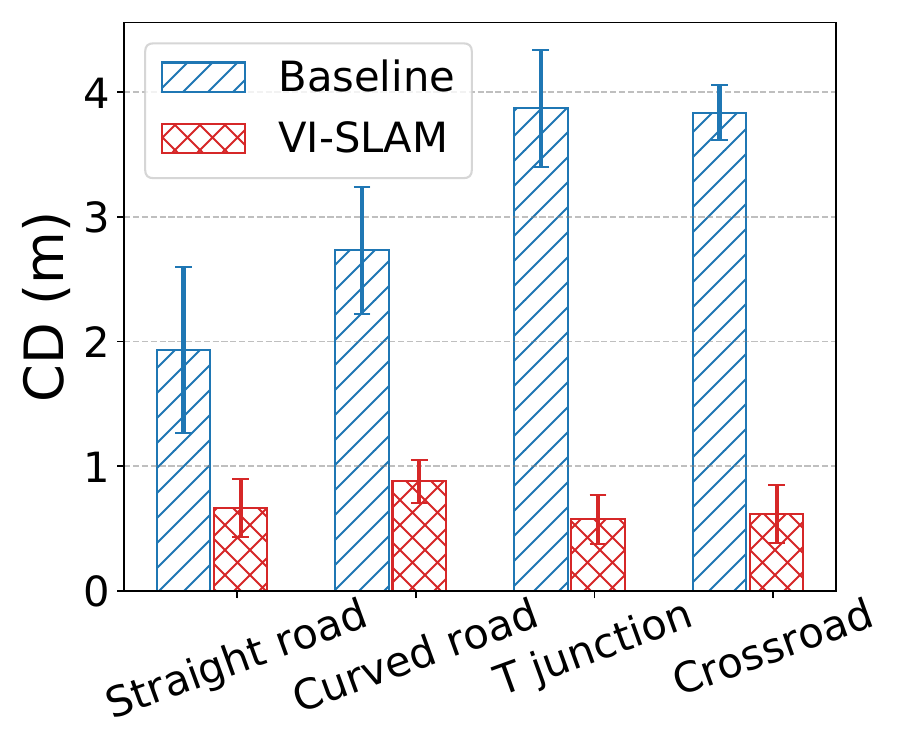}
        \caption{\rev{Performance of \sysname on different types of roads.}}
        \label{fig:robust_road}
    \end{minipage}
    \hfill
    \begin{minipage}[t]{0.485\linewidth}
        \centering
        \includegraphics[width=\linewidth]{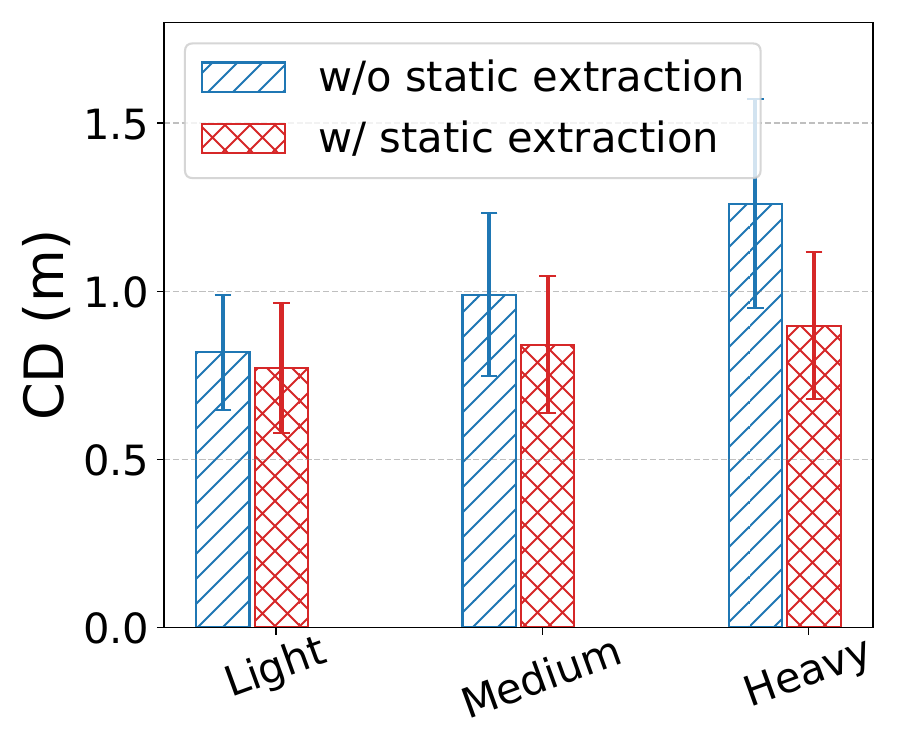}
        \caption{Performance of \sysname under different traffic conditions. }
        \label{fig:robust_dynamic}
    \end{minipage}
    \vspace{-1.5em}
\end{figure}

\subsubcompact{Road Types} 
\rev{We evaluate \sysname on different types of roads in our test scenarios.} \rev{As shown in Fig.~\ref{fig:robust_road}, \sysname surpasses the baseline on all road types, with CD consistently kept under $1\,m$.} \rev{We also observe a slight decrease in the accuracy of the map constructed on curved roads (i.e., average CD exceeds $0.9\,m$ ), which is due to the limited view of the vehicle camera and infrastructure LiDARs on curved roads and can be mitigated by increasing the infrastructure coverage \proofrev{or utilizing cloud maps}.}

\subsubcompact{Environmental Dynamics}
We compare the performance of \sysname with and without static scene extraction under different traffic conditions. The results in Fig.~\ref{fig:robust_dynamic} show that the error of \sysname without static scene extraction increases significantly under heavier traffic, while the CD of \sysname remains under $1\,m$ across all the traffic conditions. This evaluation confirms \sysname's robustness to environmental dynamics.

\section{Conclusion}
\label{sec:conclusion}

\textcolor{black}{In this paper, we present \sysname, the first infrastructure-assisted vehicular SLAM system that harnesses LiDAR measurements from distributed roadside infrastructure and cloud-aggregated references to correct cumulative drift in visual SLAM. \sysname employs an elastic point cloud registration method to align the vehicle's locally constructed map with infrastructure measurements despite non-uniform deformation, and a lightweight factor graph optimization to propagate the corrections and reconstruct a globally consistent map. To address gaps in infrastructure coverage, \sysname incorporates a cloud layer that aggregates corrected maps from prior vehicle trips and provides backup references when infrastructure is unavailable or alignment is low-confidence. We implement \sysname on real-world infrastructure testbeds and three vehicle platforms, and evaluate it on a dataset covering $17.6\,km$ of driving trajectories with $44$ infrastructure nodes across five road scenarios. Extensive evaluations demonstrate that \sysname achieves decimeter-level localization and sub-meter mapping accuracy with consumer-grade cameras, significantly outperforming state-of-the-art baselines across all scenarios. The cloud layer further improves robustness to sparse infrastructure deployment, maintaining comparable accuracy in segments without infrastructure coverage.}

\bibliographystyle{IEEEtran}
\bibliography{reference}

\begin{thebibliography}{10}
\providecommand{\url}[1]{#1}
\csname url@samestyle\endcsname
\providecommand{\newblock}{\relax}
\providecommand{\bibinfo}[2]{#2}
\providecommand{\BIBentrySTDinterwordspacing}{\spaceskip=0pt\relax}
\providecommand{\BIBentryALTinterwordstretchfactor}{4}
\providecommand{\BIBentryALTinterwordspacing}{\spaceskip=\fontdimen2\font plus
\BIBentryALTinterwordstretchfactor\fontdimen3\font minus
  \fontdimen4\font\relax}
\providecommand{\BIBforeignlanguage}[2]{{%
\expandafter\ifx\csname l@#1\endcsname\relax
\typeout{** WARNING: IEEEtran.bst: No hyphenation pattern has been}%
\typeout{** loaded for the language `#1'. Using the pattern for}%
\typeout{** the default language instead.}%
\else
\language=\csname l@#1\endcsname
\fi
#2}}
\providecommand{\BIBdecl}{\relax}
\BIBdecl

\bibitem{cui2024vilam}
\BIBentryALTinterwordspacing
J.~Cui, S.~Shi, Y.~He, J.~Niu, G.~Xing, and Z.~Ouyang, ``{VILAM}:
  Infrastructure-assisted 3d visual localization and mapping for autonomous
  driving,'' in \emph{21st USENIX Symposium on Networked Systems Design and
  Implementation (NSDI 24)}.\hskip 1em plus 0.5em minus 0.4em\relax Santa
  Clara, CA: USENIX Association, Apr. 2024, pp. 1831--1845. [Online].
  Available: \url{https://www.usenix.org/conference/nsdi24/presentation/cui}
\BIBentrySTDinterwordspacing

\bibitem{qin2018vins}
T.~Qin, P.~Li, and S.~Shen, ``Vins-mono: A robust and versatile monocular
  visual-inertial state estimator,'' \emph{IEEE Transactions on Robotics},
  vol.~34, no.~4, pp. 1004--1020, 2018.

\bibitem{elvira2019orbslam}
R.~Elvira, J.~D. Tard{\'o}s, and J.~M. Montiel, ``Orbslam-atlas: a robust and
  accurate multi-map system,'' in \emph{2019 IEEE/RSJ International Conference
  on Intelligent Robots and Systems (IROS)}.\hskip 1em plus 0.5em minus
  0.4em\relax IEEE, 2019, pp. 6253--6259.

\bibitem{geneva2020openvins}
P.~Geneva, K.~Eckenhoff, W.~Lee, Y.~Yang, and G.~Huang, ``Openvins: A research
  platform for visual-inertial estimation,'' in \emph{2020 IEEE International
  Conference on Robotics and Automation (ICRA)}.\hskip 1em plus 0.5em minus
  0.4em\relax IEEE, 2020, pp. 4666--4672.

\bibitem{cao2022gvins}
S.~Cao, X.~Lu, and S.~Shen, ``Gvins: Tightly coupled gnss--visual--inertial
  fusion for smooth and consistent state estimation,'' \emph{IEEE Transactions
  on Robotics}, vol.~38, no.~4, pp. 2004--2021, 2022.

\bibitem{cheng2022review}
J.~Cheng, L.~Zhang, Q.~Chen, X.~Hu, and J.~Cai, ``A review of visual slam
  methods for autonomous driving vehicles,'' \emph{Engineering Applications of
  Artificial Intelligence}, vol. 114, p. 104992, 2022.

\bibitem{edgeslam}
A.~J. Ben~Ali, Z.~S. Hashemifar, and K.~Dantu, ``Edge-slam: Edge-assisted
  visual simultaneous localization and mapping,'' in \emph{Proceedings of the
  18th International Conference on Mobile Systems, Applications, and
  Services}.\hskip 1em plus 0.5em minus 0.4em\relax New York, NY, USA:
  Association for Computing Machinery, 2020, p. 325–337.

\bibitem{swarmmap}
\BIBentryALTinterwordspacing
J.~Xu, H.~Cao, Z.~Yang, L.~Shangguan, J.~Zhang, X.~He, and Y.~Liu,
  ``{SwarmMap}: Scaling up real-time collaborative visual {SLAM} at the edge,''
  in \emph{19th USENIX Symposium on Networked Systems Design and Implementation
  (NSDI 22)}.\hskip 1em plus 0.5em minus 0.4em\relax Renton, WA: USENIX
  Association, Apr. 2022, pp. 977--993. [Online]. Available:
  \url{https://www.usenix.org/conference/nsdi22/presentation/xu}
\BIBentrySTDinterwordspacing

\bibitem{kazerouni2022survey}
I.~A. Kazerouni, L.~Fitzgerald, G.~Dooly, and D.~Toal, ``A survey of
  state-of-the-art on visual slam,'' \emph{Expert Systems with Applications},
  vol. 205, p. 117734, 2022.

\bibitem{dmvio}
L.~v. Stumberg and D.~Cremers, ``Dm-vio: Delayed marginalization
  visual-inertial odometry,'' \emph{IEEE Robotics and Automation Letters},
  vol.~7, no.~2, pp. 1408--1415, 2022.

\bibitem{campos2021orb}
C.~Campos, R.~Elvira, J.~J.~G. Rodr{\'\i}guez, J.~M. Montiel, and J.~D.
  Tard{\'o}s, ``Orb-slam3: An accurate open-source library for visual,
  visual--inertial, and multimap slam,'' \emph{IEEE Transactions on Robotics},
  vol.~37, no.~6, pp. 1874--1890, 2021.

\bibitem{tsintotas2022revisiting}
K.~A. Tsintotas, L.~Bampis, and A.~Gasteratos, ``The revisiting problem in
  simultaneous localization and mapping: A survey on visual loop closure
  detection,'' \emph{IEEE Transactions on Intelligent Transportation Systems},
  vol.~23, no.~11, pp. 19\,929--19\,953, 2022.

\bibitem{chiang2020performance}
K.-W. Chiang, G.-J. Tsai, H.-J. Chu, and N.~El-Sheimy, ``Performance
  enhancement of ins/gnss/refreshed-slam integration for acceptable lane-level
  navigation accuracy,'' \emph{IEEE Transactions on Vehicular Technology},
  vol.~69, no.~3, pp. 2463--2476, 2020.

\bibitem{novatel}
``Pwrpak7-e1,'' [2023]
  url={https://novatel.com/products/gnss-inertial-navigation-systems/combined-systems/pwrpak7d-e1},
  journal={Novatel}.

\bibitem{bao2022high}
Z.~Bao, S.~Hossain, H.~Lang, and X.~Lin, ``High-definition map generation
  technologies for autonomous driving: a review,'' \emph{arXiv preprint
  arXiv:2206.05400}, 2022.

\bibitem{li2022hdmapnet}
Q.~Li, Y.~Wang, Y.~Wang, and H.~Zhao, ``Hdmapnet: An online hd map construction
  and evaluation framework,'' in \emph{2022 International Conference on
  Robotics and Automation (ICRA)}.\hskip 1em plus 0.5em minus 0.4em\relax IEEE,
  2022, pp. 4628--4634.

\bibitem{he2023vi}
Y.~He, C.~Bian, J.~Xia, S.~Shi, Z.~Yan, Q.~Song, and G.~Xing, ``Vi-map:
  Infrastructure-assisted real-time hd mapping for autonomous driving,'' in
  \emph{Proceedings of the 29th Annual International Conference on Mobile
  Computing and Networking}, 2023, pp. 1--15.

\bibitem{cress2021intelligent}
C.~Cre{\ss}, Z.~Bing, and A.~C. Knoll, ``Intelligent transportation systems
  using external infrastructure: A literature survey,'' \emph{arXiv preprint
  arXiv:2112.05615}, 2021.

\bibitem{jiang2023coedge}
Z.~Jiang, N.~Ling, X.~Huang, S.~Shi, C.~Wu, X.~Zhao, Z.~Yan, and G.~Xing,
  ``Coedge: A cooperative edge system for distributed real-time deep learning
  tasks,'' in \emph{Proceedings of the 22nd International Conference on
  Information Processing in Sensor Networks}, 2023, pp. 53--66.

\bibitem{perkovic2020smart}
T.~Perkovi{\'c}, P.~{\v{S}}oli{\'c}, H.~Zargariasl, D.~{\v{C}}oko, and J.~J.
  Rodrigues, ``Smart parking sensors: State of the art and performance
  evaluation,'' \emph{Journal of Cleaner Production}, vol. 262, p. 121181,
  2020.

\bibitem{fahim2021smart}
A.~Fahim, M.~Hasan, and M.~A. Chowdhury, ``Smart parking systems: comprehensive
  review based on various aspects,'' \emph{Heliyon}, vol.~7, no.~5, 2021.

\bibitem{hu2019irobot}
L.~Hu, Y.~Miao, G.~Wu, M.~M. Hassan, and I.~Humar, ``irobot-factory: An
  intelligent robot factory based on cognitive manufacturing and edge
  computing,'' \emph{Future Generation Computer Systems}, vol.~90, pp.
  569--577, 2019.

\bibitem{LiDAR_Market}
``Lidar market size,'' [2023]
  url={https://www.mordorintelligence.com/industry-reports/global-lidar-market},
  journal={LiDAR Market Size, Overview}.

\bibitem{mur2015orb}
R.~Mur-Artal, J.~M.~M. Montiel, and J.~D. Tardos, ``Orb-slam: a versatile and
  accurate monocular slam system,'' \emph{IEEE transactions on robotics},
  vol.~31, no.~5, pp. 1147--1163, 2015.

\bibitem{ptam}
G.~Klein and D.~Murray, ``Parallel tracking and mapping for small ar
  workspaces,'' in \emph{2007 6th IEEE and ACM international symposium on mixed
  and augmented reality}.\hskip 1em plus 0.5em minus 0.4em\relax IEEE, 2007,
  pp. 225--234.

\bibitem{zhu2022nice}
Z.~Zhu, S.~Peng, V.~Larsson, W.~Xu, H.~Bao, Z.~Cui, M.~R. Oswald, and
  M.~Pollefeys, ``Nice-slam: Neural implicit scalable encoding for slam,'' in
  \emph{Proceedings of the IEEE/CVF Conference on Computer Vision and Pattern
  Recognition}, 2022, pp. 12\,786--12\,796.

\bibitem{labbe2019rtab}
M.~Labb{\'e} and F.~Michaud, ``Rtab-map as an open-source lidar and visual
  simultaneous localization and mapping library for large-scale and long-term
  online operation,'' \emph{Journal of Field Robotics}, vol.~36, no.~2, pp.
  416--446, 2019.

\bibitem{qin2019general}
T.~Qin, S.~Cao, J.~Pan, and S.~Shen, ``A general optimization-based framework
  for global pose estimation with multiple sensors,'' \emph{arXiv preprint
  arXiv:1901.03642}, 2019.

\bibitem{terraslam2025}
\BIBentryALTinterwordspacing
J.~Xu, M.~Bala, T.~Eiszler, X.~Chen, Q.~Dong, A.~Chanana, P.~Pillai, and
  M.~Satyanarayanan, ``{TerraSLAM: Towards GPS-Denied Localization},'' in
  \emph{{Proceedings of the 23rd Annual International Conference on Mobile
  Systems, Applications and Services (ACM MobiSys)}}, 2025, pp. 42--55.
  [Online]. Available: \url{https://doi.org/10.1145/3711875.3729144}
\BIBentrySTDinterwordspacing

\bibitem{van2018autonomous}
J.~Van~Brummelen, M.~O’Brien, D.~Gruyer, and H.~Najjaran, ``Autonomous
  vehicle perception: The technology of today and tomorrow,''
  \emph{Transportation research part C: emerging technologies}, vol.~89, pp.
  384--406, 2018.

\bibitem{liu2020overview}
Z.~Liu, H.~Jiang, H.~Tan, and F.~Zhao, ``An overview of the latest progress and
  core challenge of autonomous vehicle technologies,'' in \emph{MATEC Web of
  Conferences}, vol. 308.\hskip 1em plus 0.5em minus 0.4em\relax EDP Sciences,
  2020, p. 06002.

\bibitem{orchestrating2025}
\BIBentryALTinterwordspacing
Y.~Zhang, Y.~Mao, H.~Wang, Z.~Yu, S.~Guo, J.~Zhang, L.~Wang, and B.~Guo,
  ``{Orchestrating Joint Offloading and Scheduling for Low-Latency Edge
  SLAM},'' \emph{{IEEE Transactions on Mobile Computing}}, vol.~24, no.~8, pp.
  6901--6917, 2025. [Online]. Available:
  \url{https://doi.org/10.1109/TMC.2025.3547256}
\BIBentrySTDinterwordspacing

\bibitem{liu2025edge}
\BIBentryALTinterwordspacing
X.~Liu, S.~Wen, J.~Zhao, T.~Z. Qiu, and H.~Zhang, ``{Edge-Assisted Multi-Robot
  Visual-Inertial SLAM With Efficient Communication},'' \emph{IEEE Transactions
  on Automation Science and Engineering}, vol.~22, pp. 2186--2198, 2025.
  [Online]. Available: \url{https://doi.org/10.1109/TASE.2024.3376427}
\BIBentrySTDinterwordspacing

\bibitem{kalliola2026self}
\BIBentryALTinterwordspacing
J.~Kalliola, L.~Suomela, S.~Moreschini, and D.~H{\"a}stbacka,
  ``{Self-Organizing Edge Computing Distribution Framework for Visual SLAM},''
  \emph{IEEE Robotics and Automation Letters}, vol.~11, no.~5, pp. 6328--6335,
  2026. [Online]. Available: \url{https://doi.org/10.1109/LRA.2026.3679267}
\BIBentrySTDinterwordspacing

\bibitem{he2021vi}
Y.~He, L.~Ma, Z.~Jiang, Y.~Tang, and G.~Xing, ``Vi-eye: semantic-based 3d point
  cloud registration for infrastructure-assisted autonomous driving,'' in
  \emph{Proceedings of the 27th Annual International Conference on Mobile
  Computing and Networking}, 2021, pp. 573--586.

\bibitem{he2022automatch}
Y.~He, L.~Ma, J.~Cui, Z.~Yan, G.~Xing, S.~Wang, Q.~Hu, and C.~Pan, ``Automatch:
  Leveraging traffic camera to improve perception and localization of
  autonomous vehicles,'' in \emph{Proceedings of the 20th ACM Conference on
  Embedded Networked Sensor Systems}, 2022, pp. 16--30.

\bibitem{eventeye_2026}
\BIBentryALTinterwordspacing
J.~Xia, Y.~He, C.~Bian, Z.~Yan, and G.~Xing, ``{EventEye: Towards
  High-Frequency Perception Enhancement for Autonomous Vehicles Using
  Infrastructure-Mounted Event Cameras},'' in \emph{Proceedings of the 24th ACM
  Conference on Embedded Networked Sensor Systems (SenSys 2026)}, 2026, pp.
  803--817. [Online]. Available: \url{https://doi.org/10.1145/3774906.3800471}
\BIBentrySTDinterwordspacing

\bibitem{shi2022vips}
S.~Shi, J.~Cui, Z.~Jiang, Z.~Yan, G.~Xing, J.~Niu, and Z.~Ouyang, ``Vips:
  Real-time perception fusion for infrastructure-assisted autonomous driving,''
  in \emph{Proceedings of the 28th Annual International Conference on Mobile
  Computing And Networking}, 2022, pp. 133--146.

\bibitem{2022Handling}
M.~Buchholz, J.~Müller, M.~Herrmann, J.~Strohbeck, B.~Vlz, M.~Maier,
  J.~Paczia, O.~Stein, H.~Rehborn, and R.-W. Henn, ``Handling occlusions in
  automated driving using a multiaccess edge computing server-based environment
  model from infrastructure sensors,'' \emph{IEEE Intelligent Transportation
  Systems Magazine}, no.~3, p.~14, 2022.

\bibitem{ibrahim2020wi}
M.~Ibrahim, A.~Rostami, B.~Yu, H.~Liu, M.~Jawahar, V.~Nguyen, M.~Gruteser,
  F.~Bai, and R.~Howard, ``Wi-go: accurate and scalable vehicle positioning
  using wifi fine timing measurement,'' in \emph{Proceedings of the 18th
  International Conference on Mobile Systems, Applications, and Services},
  2020, pp. 312--324.

\bibitem{hassan2013vehicle}
O.~Hassan, I.~Adly, and K.~Shehata, ``Vehicle localization system based on
  ir-uwb for v2i applications,'' in \emph{2013 8th International Conference on
  Computer Engineering \& Systems (ICCES)}.\hskip 1em plus 0.5em minus
  0.4em\relax IEEE, 2013, pp. 133--137.

\bibitem{kiss2019gps}
D.~Kiss-Ill{\'e}s, C.~Barrado, and E.~Salam{\'\i}, ``Gps-slam: an augmentation
  of the orb-slam algorithm,'' \emph{Sensors}, vol.~19, no.~22, p. 4973, 2019.

\bibitem{guo2020deep}
Y.~Guo, H.~Wang, Q.~Hu, H.~Liu, L.~Liu, and M.~Bennamoun, ``Deep learning for
  3d point clouds: A survey,'' \emph{IEEE transactions on pattern analysis and
  machine intelligence}, vol.~43, no.~12, pp. 4338--4364, 2020.

\bibitem{kim2020remove}
G.~Kim and A.~Kim, ``Remove, then revert: Static point cloud map construction
  using multiresolution range images,'' in \emph{2020 IEEE/RSJ International
  Conference on Intelligent Robots and Systems (IROS)}.\hskip 1em plus 0.5em
  minus 0.4em\relax IEEE, 2020, pp. 10\,758--10\,765.

\bibitem{Sol2017Quaternion}
J.~Solà, ``Quaternion kinematics for the error-state kalman filter,'' 2017.

\bibitem{2021Stability}
J.~J.~D. Rubio, ``Stability analysis of the modified levenberg-marquardt
  algorithm for the artificial neural network training,'' \emph{IEEE
  Transactions on Neural Networks and Learning Systems}, vol.~PP, no.~99, pp.
  1--15, 2021.

\bibitem{kaess2012isam2}
M.~Kaess, H.~Johannsson, R.~Roberts, V.~Ila, J.~J. Leonard, and F.~Dellaert,
  ``isam2: Incremental smoothing and mapping using the bayes tree,'' \emph{The
  International Journal of Robotics Research}, vol.~31, no.~2, pp. 216--235,
  2012.

\bibitem{mapplusplus2024}
\BIBentryALTinterwordspacing
X.~Zhang, H.~Zhu, Y.~Duan, W.~Zhang, L.~Shangguan, Y.~Zhang, J.~Ji, and
  Y.~Zhang, ``{Map++: Towards User-Participatory Visual SLAM Systems with
  Efficient Map Expansion and Sharing},'' in \emph{{ACM MobiCom}}, 2024.
  [Online]. Available: \url{https://doi.org/10.1145/3636534.3649386}
\BIBentrySTDinterwordspacing

\bibitem{livox}
``Horizon,'' [2020] url={https://www.livoxtech.com/horizon}, journal={Livox}.

\bibitem{d455}
``D455,'' [2023] url={https://www.intelrealsense.com/depth-camera-d455},
  journal={Realsense}.

\bibitem{hap}
``Hap,'' [2023] url={https://www.livoxtech.com/hap}, journal={Livox}.

\bibitem{ins570d}
``ind570d,'' [2023] url={https://www.asensing.com/en/technical/1},
  journal={Asense}.

\bibitem{shan2020lio}
T.~Shan, B.~Englot, D.~Meyers, W.~Wang, C.~Ratti, and D.~Rus, ``Lio-sam:
  Tightly-coupled lidar inertial odometry via smoothing and mapping,'' in
  \emph{2020 IEEE/RSJ International Conference on Intelligent Robots and
  Systems (IROS)}.\hskip 1em plus 0.5em minus 0.4em\relax IEEE, 2020, pp.
  5135--5142.

\bibitem{Geiger2012are}
A.~Geiger, P.~Lenz, and R.~Urtasun, ``Are we ready for autonomous driving? the
  kitti vision benchmark suite,'' in \emph{2012 IEEE Conference on Computer
  Vision and Pattern Recognition}, 2012, pp. 3354--3361.

\bibitem{euroc}
\BIBentryALTinterwordspacing
M.~Burri, J.~Nikolic, P.~Gohl, T.~Schneider, J.~Rehder, S.~Omari, M.~W.
  Achtelik, and R.~Siegwart, ``The euroc micro aerial vehicle datasets,''
  \emph{The International Journal of Robotics Research}, 2016. [Online].
  Available:
  \url{http://ijr.sagepub.com/content/early/2016/01/21/0278364915620033.abstract}
\BIBentrySTDinterwordspacing

\bibitem{M2DGR}
J.~Yin, A.~Li, T.~Li, W.~Yu, and D.~Zou, ``M2dgr: A multi-sensor and
  multi-scenario slam dataset for ground robots,'' \emph{IEEE Robotics and
  Automation Letters}, pp. 1--1, 2021.

\bibitem{hilti}
\BIBentryALTinterwordspacing
L.~Zhang, M.~Helmberger, L.~F.~T. Fu, D.~Wisth, M.~Camurri, D.~Scaramuzza, and
  M.~Fallon, ``Hilti-oxford dataset: A millimeter-accurate benchmark for
  simultaneous localization and mapping,'' \emph{IEEE Robotics and Automation
  Letters}, vol.~8, no.~1, p. 408–415, Jan. 2023. [Online]. Available:
  \url{http://dx.doi.org/10.1109/LRA.2022.3226077}
\BIBentrySTDinterwordspacing

\bibitem{koide2021voxelized}
K.~Koide, M.~Yokozuka, S.~Oishi, and A.~Banno, ``Voxelized gicp for fast and
  accurate 3d point cloud registration,'' in \emph{2021 IEEE International
  Conference on Robotics and Automation (ICRA)}.\hskip 1em plus 0.5em minus
  0.4em\relax IEEE, 2021, pp. 11\,054--11\,059.

\bibitem{ren2022corri2p}
S.~Ren, Y.~Zeng, J.~Hou, and X.~Chen, ``Corri2p: Deep image-to-point cloud
  registration via dense correspondence,'' \emph{IEEE Transactions on Circuits
  and Systems for Video Technology}, 2022.

\bibitem{zhang20233d}
X.~Zhang, J.~Yang, S.~Zhang, and Y.~Zhang, ``3d registration with maximal
  cliques,'' in \emph{Proceedings of the IEEE/CVF Conference on Computer Vision
  and Pattern Recognition}, 2023, pp. 17\,745--17\,754.

\bibitem{du2007extension}
S.~Du, N.~Zheng, S.~Ying, Q.~You, and Y.~Wu, ``An extension of the icp
  algorithm considering scale factor,'' in \emph{2007 IEEE International
  Conference on Image Processing}, vol.~5.\hskip 1em plus 0.5em minus
  0.4em\relax IEEE, 2007, pp. V--193.

\end{thebibliography}

\end{document}